\documentclass[10pt,twocolumn,letterpaper]{article}

\usepackage[pagenumbers]{cvpr} 

\usepackage{duckuments}
\usepackage{caption}
\usepackage{booktabs}
\usepackage{multirow}
\usepackage{graphicx}
\usepackage{colortbl}
\newcommand{\suppref}[1]{\textcolor{cvprblue}{#1}}

\definecolor{cvprblue}{rgb}{0.21,0.49,0.74}
\usepackage[pagebackref,breaklinks,colorlinks,allcolors=cvprblue]{hyperref}

\makeatletter
\newcommand{\paragrapht}{\@startsection{paragraph}{4}{\z@}%
  {0pt}
  {-1em}
  {\normalfont\normalsize\bfseries}}
\makeatother

\def\confName{CVPR}
\def\confYear{2027}

\title{Your 3D Tracker Can Do Better Without Retraining}

\author{
Seokyeong Lee$^{1}$ \quad
Jahyeok Koo$^{1}$ \quad
Seokju Cho$^{1,2}$ \quad
In\`{e}s Hyeonsu Kim$^{3}$ \\
Junghyun Park$^{1}$ \quad
Jaeyeong Kim$^{1}$ \quad
Mungyeom Kim$^{1}$ \quad
Seungryong Kim$^{1}$ \\[0.6em]
$^{1}$KAIST AI \quad
$^{2}$NVIDIA \quad
$^{3}$California Institute of Technology \\[0.4em]
{\small \href{https://cvlab-kaist.github.io/TrackOpt/}{\texttt{https://cvlab-kaist.github.io/TrackOpt/}}}
}

\begin{document}
\twocolumn[{%
\renewcommand\twocolumn[1][]{#1}%
\maketitle
\vspace{-2.0em}
\begin{center}
  \captionsetup{type=figure}
  \includegraphics[width=\textwidth]{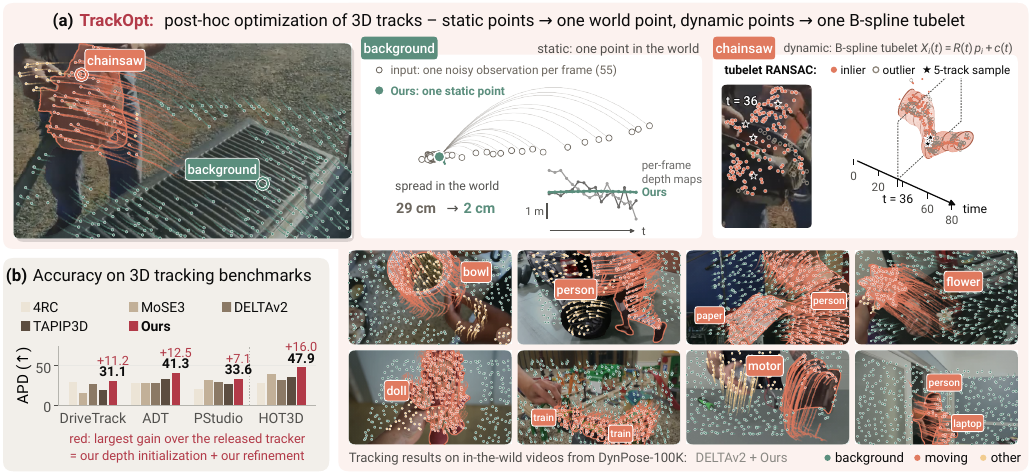}
  \vspace{-1.5em}
    \captionof{figure}{%
        \textbf{Training-free refinement of off-the-shelf 3D point tracks.}
        Our post-hoc optimization reduces depth drift and trajectory jitter by exploiting geometric constraints shared across observations.
        \textbf{(a)}~Qualitative refinement of DELTAv2~\cite{ngo2025deltav2} on in-the-wild videos. Middle: 55 observations of a static background point span 29\,cm in world space, reduced to 2\,cm after refinement. Right: tubelet RANSAC fits the motion of a chainsaw as it is lifted and turned. Bottom right: further refinement results on DynPose-100K~\cite{rockwell2025dynpose}.
        \textbf{(b)}~APD ($\uparrow$) on 3D tracking benchmarks. Red indicates the largest gain over baseline, combining improved depth initialization and geometric refinement.
    }
  \label{fig:teaser}
\end{center}
\vspace{0.5em}
}]

\begin{abstract}
3D point tracking remains constrained by the scarcity of ground-truth annotations, limiting the generalization of learned trackers to real-world scenes. Recent advances have primarily addressed this limitation through improved tracking architectures and training strategies, yet depth drift and jitter often persist in real-world predictions. In this paper, we show that 3D point trackers can be improved without retraining through per-scene, post-hoc optimization. We identify two sources of geometric redundancy that constrain time-varying tracking errors: repeated observations of static points provide constraints on frame-dependent depth and camera-scale inconsistencies, while trajectories on the same moving object constrain its motion despite noisy individual depth estimates. Building on this insight, we introduce \textbf{TrackOpt}, which refines pretrained 3D tracks by aligning static observations in a shared world coordinate system and fitting coherent motion to groups of tracks belonging to the same moving object. Across diverse pretrained trackers, TrackOpt improves APD by up to 6.5 points on TAP-Vid-3D and 5.8 points on HOT3D through post-hoc refinement, without retraining. Our code will be publicly released upon acceptance. 
\end{abstract}

\section{Introduction}
\label{sec:intro}

\begin{figure*}
  \centering
  \includegraphics[width=\textwidth]{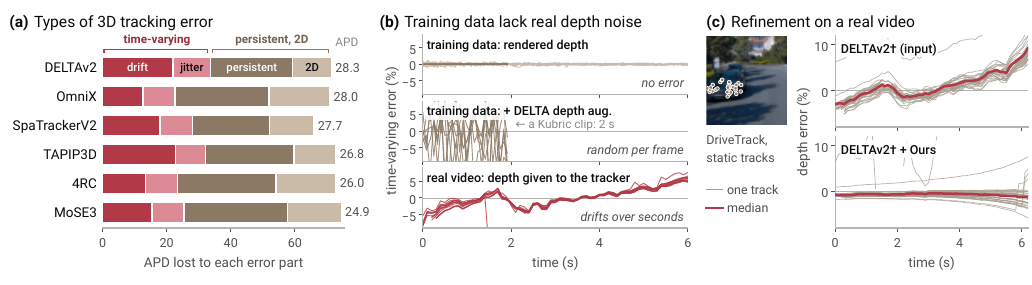}\vspace{-10pt}
    \caption{\textbf{What post-hoc optimization can do about tracker noise.}
    (a)~Tracker error decomposition on TAP-Vid-3D~\cite{koppula2024tapvid3d}, highlighting time-varying depth drift and jitter.
    (b)~Time-varying depth errors in synthetic training data~\cite{greff2021kubric} with DELTA~\cite{ngo2025delta}'s depth augmentation, compared with real depth errors in (c). Unlike the synthetic training data, real-video depth exhibits temporally correlated drift.
    (c)~Depth errors of static tracks in a DriveTrack~\cite{balasingam2024drivetrack} video, before (top) and after (bottom) refining DELTAv2 predictions. Thin lines represent individual tracks, and the thick line is their median. Our refinement substantially reduces the temporal drift inherited from the depth input.}
    \vspace{-10pt}
  \label{fig:analysis}
\end{figure*}

Tracking arbitrary points in 3D from monocular videos is challenging, requiring accurate depth and motion estimates despite camera movement, occlusions, and diverse object dynamics. To address these challenges, recent methods have advanced tracking architectures~\cite{ngo2025deltav2, zhang2026d4rt, lu2026track4world},
geometry-aware representations~\cite{zhang2026tapip3d, xiao2025spatialtracker, jain2026trackeverything}, and structured motion models~\cite{cheng2026mose3, jiang2026omnix, som2024}. However, obtaining ground-truth 3D trajectories from real videos remains difficult, often relying on specialized capture systems or additional geometric supervision~\cite{joo_iccv_2015,Pan_2023_ICCV,koppula2024tapvid3d}. Consequently, many trackers rely heavily on synthetic training data~\cite{greff2021kubric,pointodyssey}, whose depth and motion characteristics do not fully reflect those of real-world videos.
Thus, although advances in architecture and training have improved tracking accuracy, the predictions of pretrained models still contain substantial errors (Fig.~\ref{fig:teaser}-(a)).
This raises a natural question: \emph{Are further training and architectural changes the only ways to improve 3D point tracking?}

To investigate this question, we analyze the errors of pretrained 3D trackers~\cite{ngo2025deltav2, jiang2026omnix, xiao2025spatialtracker, zhang2026tapip3d, luo20264rc, cheng2026mose3} on real-world videos. As shown in Fig.~\ref{fig:analysis}-(a), tracking errors contain both persistent and time-varying components, including temporal depth drift and jitter. Fig.~\ref{fig:analysis}-(b) further shows that real-video depth estimates exhibit temporally correlated drift that is poorly represented by synthetic depth~\cite{greff2021kubric} or conventional frame-wise augmentation~\cite{ngo2025delta, ngo2025deltav2}. Importantly, while these time-varying errors are difficult to resolve from individual trajectories, videos provide shared geometric constraints across points and time that can guide their refinement. In particular, we identify two sources of geometric redundancy: repeated observations of static points constrain their world-space locations and frame-dependent depth inconsistencies, while trajectories belonging to the same moving object jointly constrain its motion despite noisy individual depth estimates.

Motivated by these observations, we introduce \textbf{TrackOpt}, a training-free framework that exploits geometric redundancy in videos to refine pretrained 3D point tracks through scene-specific optimization. Given 3D tracks and instance masks for object grouping, TrackOpt combines static world anchoring to correct frame-dependent depth and camera-scale inconsistencies with group-wise tubelet RANSAC~\cite{fischler1981random} to fit object-specific, B-spline-parameterized rigid motion models, as illustrated in Fig.~\ref{fig:teaser}-(a). By incorporating these constraints, our approach reduces temporal depth drift and jitter without retraining the underlying tracker, as illustrated in Fig.~\ref{fig:analysis}-(c).

We extensively evaluate TrackOpt on real-world benchmarks~\cite{koppula2024tapvid3d, banerjee2025hot3d} using trackers with diverse architectures~\cite{ngo2025deltav2, zhang2026tapip3d, xiao2025spatialtracker}. Our refinement consistently improves their predictions, achieving competitive or superior performance to recent methods without retraining or target-domain adaptation. Qualitative results on unconstrained videos from DynPose-100K~\cite{rockwell2025dynpose} further demonstrate its applicability to diverse real-world scenes.

Our contributions are summarized as follows:
\begin{itemize}
    \item We characterize temporal depth errors in pretrained 3D trackers and identify two complementary sources of geometric redundancy: static world-space consistency and shared object motion.
    \item We introduce a tracker-agnostic framework that leverages these constraints to refine pretrained 3D trajectories without retraining, demonstrating improvements beyond stronger depth initialization and additional training.
\end{itemize}

\section{Related works}
\label{sec:relwork}

\paragraph{3D point tracking.}
Point tracking has progressed from estimating 2D trajectories across video frames~\cite{harley2022particle,doersch2023tapir,karaev2024cotracker3,cho2024local} to recovering motion in 3D~\cite{SpatialTracker,ngo2025delta,ngo2025deltav2}. Recent methods increasingly incorporate geometry and motion coherence into learned tracking models. Seurat~\cite{seurat} infers depth changes from spatiotemporal relationships among 2D tracks, while TAPIP3D~\cite{zhang2026tapip3d} leverages camera-stabilized 3D representations and spatial neighborhoods. SpatialTrackerV2~\cite{xiao2025spatialtracker} explicitly models camera motion and scene geometry, while Point4D~\cite{jeon2026point4d} extends tracking across temporal chunks by re-querying predicted 3D endpoints. D4RT~\cite{zhang2026d4rt} jointly predicts depth, point correspondences, and camera parameters through a unified architecture, while Track4World~\cite{lu2026track4world} estimates dense world-centric trajectories from pairwise 3D motion. OmniX~\cite{jiang2026omnix} separates static geometry from dynamic motion, and TrackEverything~\cite{jain2026trackeverything} exploits persistent scene representations and static/dynamic classification for long-range tracking. MoSE3~\cite{cheng2026mose3} further models locally coherent motion through SE(3) transformations. While prior trackers incorporate static world-space consistency~\cite{zhang2026tapip3d,xiao2025spatialtracker,jiang2026omnix}, we leverage static observations to correct frame-dependent depth errors and camera translation scale in pretrained tracks, alongside shared object-motion constraints through post-hoc optimization.

\paragrapht{Post-hoc geometric refinement.}
Geometric optimization has long been used to refine stereo and depth estimates~\cite{barron2016fbs}, extending to temporal depth and camera consistency in videos~\cite{luo2020cvd,kopf2021rcvd,Zhang2022StructureAM}.
More recently, it has been applied to refining learned 3D reconstructions~\cite{dust3r_cvpr24,glob3r2026} and improving 3D annotations from pretrained predictions~\cite{huang2024training,lee2026plot}.
For dynamic scenes, OmniMotion~\cite{wang2023omnimotion} optimizes a canonical quasi-3D representation for 2D point tracking, while DecoMotion~\cite{li2024decomposition} extends this approach by decomposing static and dynamic components into separate canonical volumes.
BA-Track~\cite{Chen_2025_batrack} combines learned motion decomposition with bundle adjustment and depth refinement for dynamic scene reconstruction.
Shape of Motion~\cite{som2024} represents scene dynamics using shared SE(3) motion bases, and MoSca~\cite{lei2024mosca} optimizes coherent motion through deformable scaffolds.
While these optimization-based approaches primarily target 2D point tracking or dynamic scene reconstruction, our work directly refines off-the-shelf 3D point tracks without retraining.
Accordingly, our quantitative comparisons focus on methods evaluated under the 3D point tracking protocol.

\section{Methods}
\label{sec:methods}

\begin{figure}[t]
    \centering
    \includegraphics[width=\linewidth]{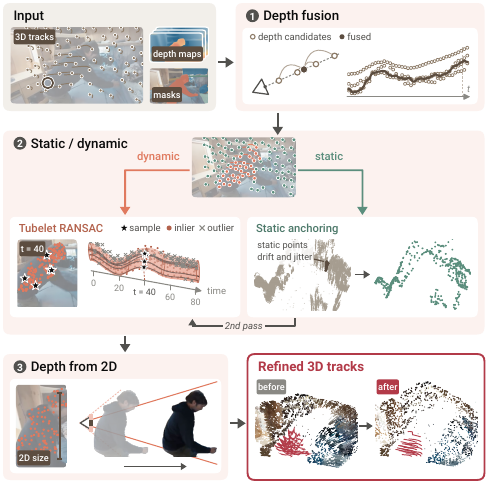}\vspace{-5pt}
    \caption{
    \textbf{Overview of TrackOpt.}
    Given 3D trajectories, depth estimates, camera poses, and instance masks, we fuse depth hypotheses and fit static and rigid-motion models via group-wise tubelet RANSAC.
    Static world anchoring corrects frame-dependent depth and camera translation scales before a second fitting pass.
    Finally, 2D-based depth-motion correction compensates for underestimated camera-axis motion.
    The resulting models refine 3D trajectories without retraining.
    }
    \vspace{-10pt}
    \label{fig:overview}
\end{figure}

We introduce TrackOpt, a training-free framework for refining pretrained 3D point tracks through scene-specific optimization.
As shown in Fig.~\ref{fig:overview}, our approach exploits complementary geometric constraints from static observations and shared object motion.
We first analyze tracking errors (Sec.~\ref{sec:noise_analysis}), formulate the refinement problem (Sec.~\ref{sec:problem}), and present our geometric optimization procedure (Sec.~\ref{sec:refinement}).
More implementation details are provided in Supp.~\suppref{B}.

\subsection{Motivation}
\label{sec:noise_analysis}

Despite advances in tracking architectures, pretrained 3D trackers exhibit persistent errors and time-varying depth drift and jitter, as shown in Fig.~\ref{fig:analysis}-(a).
Learned depth and tracking models may depend on training distributions, potentially leaving residual errors in unseen scenes.
Fig.~\ref{fig:analysis}-(b) highlights a discrepancy between synthetic and real-video depth: rendered depth lacks the temporally correlated drift observed in real estimates, which conventional frame-wise augmentation~\cite{ngo2025delta,ngo2025deltav2} fails to capture.
Although improved depth models and training strategies may alleviate these errors, we pursue a complementary approach based on scene-specific geometric constraints.

Importantly, depth errors ambiguous along individual camera rays can be constrained by geometric relationships shared across observations.
Repeated observations of static points constrain frame-dependent depth errors and camera translation scale, while trajectories of points on the same moving object jointly constrain shared motion despite noisy individual depth estimates.
TrackOpt exploits these complementary constraints through static world anchoring and group-wise tubelet fitting, reducing temporal depth drift as illustrated in Fig.~\ref{fig:analysis}-(c).
We further evaluate these constraints and provide additional analyses in Sec.~\ref{sec:experiments}.

\subsection{Problem formulation}
\label{sec:problem}

Given trajectories from a pretrained 3D point tracker, we denote the camera-space position, image location, and visibility of point $i$ at frame $t$ by $\mathbf{x}_{i,t}\in\mathbb{R}^3$, $\mathbf{u}_{i,t}\in\mathbb{R}^2$, and $v_{i,t}$, respectively.
We additionally use monocular depth maps, estimated camera poses $\mathbf{T}_{c\rightarrow w}(t)$, and instance masks.
The input includes query trajectories to be refined and support trajectories for geometric fitting.
Our goal is to refine the trajectories as $\hat{\mathbf{x}}_{i,t}$ while preserving reliable image correspondences and improving 3D consistency.

Predicted 3D tracks provide both 2D correspondences and depth estimates.
While 2D correspondences are relatively reliable, depth estimates may contain frame-dependent scale drift and point-specific errors (Fig.~\ref{fig:analysis}-(a); see also Supp.~\suppref{D}).
We therefore focus on depth refinement while preserving the original 2D correspondences and visibility.
The refined 3D trajectories are recovered by combining corrected depths with the original 2D tracks, with ungrouped trajectories handled independently (see Supp.~\suppref{B}).

\subsection{Geometric refinement of pretrained tracks}
\label{sec:refinement}

We refine depth estimates by exploiting geometric redundancy across static observations and shared object motion.
Our procedure combines multi-source depth fusion, group-wise tubelet fitting, and static world anchoring, followed by a 2D-based correction of residual depth motion.

\paragrapht{Multi-source depth fusion.}
Pretrained depth estimators exhibit varying accuracy across domains, potentially propagating depth errors into 3D trajectories.
To reduce reliance on any single estimator, we aggregate depth hypotheses $\mathcal{Z}_{i,t}=\{z_{i,t}^{(m)}\}_{m=1}^{M}$ from the tracker and multiple pretrained depth models.
We align their scales using robust clip-wise median ratios and fuse them in log-depth space.

Nevertheless, depth fusion alone cannot resolve temporal inconsistencies or determine which hypotheses best satisfy scene geometry.
We therefore retain individual depth hypotheses during subsequent optimization, allowing shared geometric constraints to guide depth refinement.

\paragrapht{Group-wise tubelet RANSAC.}
To exploit shared object motion, we group trajectories by their most frequent instance-mask assignments across visible frames, using video-consistent masks~\cite{carion2025sam3segmentconcepts}.
Uncertain assignments are resolved using geometric-motion affinity and density-based clustering~\cite{3001460.3001507}, while ungrouped tracks undergo independent refinement (see Supp.~\suppref{B}). 
For each dynamic group $g$, we model the world-space trajectory of point $i$ as
\begin{equation}
    \hat{\mathbf{X}}_i(t)=\mathbf{R}_g(t)\mathbf{p}_i+\mathbf{c}_g(t), \qquad i\in g,
    \label{eq:tubelet}
\end{equation}
where $\mathbf{p}_i$ is the canonical point position, and $\mathbf{R}_g(t)\in SO(3)$ and $\mathbf{c}_g(t)\in\mathbb{R}^3$ denote the shared rotation and translation.
We parameterize rotation in the Lie algebra of $SO(3)$ and translation using cubic B-splines, yielding motion models that enforce cross-track consistency within each object, termed \emph{tubelets}.

We estimate tubelets through RANSAC~\cite{fischler1981random}, generating hypotheses from five sampled trajectories (see Supp.~\suppref{B} for sampling details).
Each hypothesis is initialized by fitting per-frame rigid transformations, followed by B-spline approximation.
We evaluate hypotheses using normalized 2D reprojection and log-depth residuals:
\begin{align}
    E_{i,t} &= \left(\frac{e_{i,t}^{2D}}{\tau_{2D}}\right)^2+\left(\frac{e_{i,t}^{z}}{\tau_z}\right)^2, \label{eq:tubelet_residual}\\
    e_{i,t}^{2D} &= \|\pi_t(\hat{\mathbf{X}}_i(t))-\mathbf{u}_{i,t}\|_2, \nonumber\\
    e_{i,t}^{z} &= \min_m \left|\log\hat{z}_{i,t}-\log z_{i,t}^{(m)}\right|, \nonumber
\end{align}
where $\pi_t$ denotes projection into frame $t$, $\hat{z}_{i,t}$ is the predicted camera-space depth, and $\tau_{2D}$ and $\tau_z$ normalize the residuals.
We select hypotheses using MSAC consensus and refine the selected models through Cauchy-robust optimization over inlier observations.

For static groups, we instead impose $\hat{\mathbf{X}}_i(t)=\mathbf{p}_i$, with static and dynamic models selected by their geometric support, as described below.
Although tubelets assume rigid motion, they can provide useful geometric constraints even for articulated motion, as examined in Sec.~\ref{sec:exp_analysis}.

\paragrapht{Static world anchoring.}
Although tubelet fitting constrains object-wise motion, it cannot fully resolve frame-dependent inconsistencies between depth estimates and camera geometry.
We identify static groups by comparing static and rigid-motion models under the same geometric residual, favoring the simpler static model when both explain observations comparably well.
When the two models have comparable support, we additionally assess static consistency using 2D tracks and camera poses (see Supp.~\suppref{B}).

We exploit the world-space invariance of static points to estimate per-source depth corrections and camera translation scale.
Specifically, observations of each static point must satisfy
\begin{equation}
    \mathbf{p}_i \approx
    \mathbf{T}_{c\rightarrow w}(t;s)
    \left[
        e^{f_m(t)}z_{i,t}^{(m)}\mathbf{r}(\mathbf{u}_{i,t})
    \right],
    \label{eq:static_anchor}
\end{equation}
where $\mathbf{r}(\cdot)$ denotes the back-projection ray, $f_m(t)$ is an independently estimated frame-wise log-depth correction for source $m$, and $s$ is a single camera translation scale, with rotations held fixed.
We alternately estimate depth corrections and camera translation scale from static world-space consistency, using robust median updates and a one-dimensional scale search. We fix the global scale ambiguity relative to a reference depth source, maintaining scale consistency with the remaining tracks.

We apply depth corrections only to static tracks, as they may also capture residual camera-pose errors, while the corrected camera translation scale is shared across the scene.
Using updated depth and camera geometry, we then refit the group-wise motion models to refine the trajectories.

\ifdefined\cellcolor\else\errmessage{table needs \string\usepackage{colortbl} in the preamble}\fi
\definecolor{tfobestbg}{rgb}{0.934,0.830,0.842}
\definecolor{tfosecondbg}{rgb}{0.970,0.938,0.943}
\definecolor{tfoup}{rgb}{0.267,0.418,0.368}
\definecolor{tfodown}{rgb}{0.659,0.359,0.279}
\definecolor{tfozero}{rgb}{0.541,0.537,0.518}
\providecommand{\tfobest}[1]{\cellcolor{tfobestbg}{#1}}
\providecommand{\tfosecond}[1]{\cellcolor{tfosecondbg}{#1}}
\providecommand{\tfoshowgain}{1}
\providecommand{\tfogainup}[1]{\ifnum\tfoshowgain=1\,{\tiny\color{tfoup}#1}\fi}
\providecommand{\tfogaindown}[1]{\ifnum\tfoshowgain=1\,{\tiny\color{tfodown}#1}\fi}
\providecommand{\tfogainzero}[1]{\ifnum\tfoshowgain=1\,{\tiny\color{tfozero}#1}\fi}
\providecommand{\tfomissing}{-}

\begin{table*}[t]
\centering
\caption{
\textbf{3D point tracking on TAP-Vid-3D~\cite{koppula2024tapvid3d} \texttt{minival}.}
Official metrics ($\times100$) with median depth scaling and ground-truth intrinsics.
For DELTAv2 and TAPIP3D, intermediate rows replace the tracker's input depth model (and camera poses for TAPIP3D) with ours, separating initialization gains from subsequent refinement.
For SpatialTrackerV2 and CoTracker3 + MegaSaM, $+$Ours refines their predictions without changing the initial depth estimates.
Small numbers indicate changes from the preceding row;
\colorbox{tfobestbg}{best} and \colorbox{tfosecondbg}{second-best} results are highlighted.
Refinement preserves visibility; OA changes arise from changes to tracker inputs.
$\dagger$ TrackCraft3R chains short-clip predictions; other methods~\cite{karhade2025any4d, cheng2026mose3} may not target 3D point tracking, potentially explaining lower performance.
See Supp.~\suppref{A} for details.
}\vspace{-10pt}
\small
\tabcolsep=0.12em
\begin{tabular*}{\linewidth}{@{\extracolsep{\fill}}l ccc ccc ccc ccc}
\toprule
\multirow{2}[2]{*}{\textbf{Method}} & \multicolumn{3}{c}{\textbf{DriveTrack}} & \multicolumn{3}{c}{\textbf{ADT}} & \multicolumn{3}{c}{\textbf{PStudio}} & \multicolumn{3}{c}{\textbf{Average}} \\
\cmidrule(lr){2-4}\cmidrule(lr){5-7}\cmidrule(lr){8-10}\cmidrule(lr){11-13}
 & AJ~$\uparrow$ & $\text{APD}_{3D}$~$\uparrow$ & OA~$\uparrow$ & AJ~$\uparrow$ & $\text{APD}_{3D}$~$\uparrow$ & OA~$\uparrow$ & AJ~$\uparrow$ & $\text{APD}_{3D}$~$\uparrow$ & OA~$\uparrow$ & AJ~$\uparrow$ & $\text{APD}_{3D}$~$\uparrow$ & OA~$\uparrow$ \\
\midrule
MoSE3~\cite{cheng2026mose3}
  & 9.5 & 15.0 & 80.2 & 19.6 & 27.7 & 88.7 & 21.4 & 31.9 & \tfosecond{85.6} & 16.8 & 24.9 & 84.9 \\
Any4D~\cite{karhade2025any4d}
  & 8.0 & 12.6 & 78.8 & 11.6 & 17.3 & 81.7 & 6.1 & 11.3 & 76.5 & 8.5 & 13.7 & 79.0 \\
4RC~\cite{luo20264rc}
  & 21.5 & 28.8 & 84.6 & 20.4 & 28.3 & 83.8 & 12.8 & 20.9 & 77.9 & 18.2 & 26.0 & 82.1 \\
OmniX~\cite{jiang2026omnix}
  & 19.4 & 26.4 & 83.8 & 24.8 & 33.6 & 84.4 & 14.9 & 24.0 & 79.3 & 19.7 & 28.0 & 82.5 \\
Point4D~\cite{jeon2026point4d}
  & 2.7 & 5.2 & 76.8 & 4.8 & 9.3 & 69.2 & 5.6 & 10.4 & 78.7 & 4.4 & 8.3 & 74.9 \\
TrackEverything~\cite{jain2026trackeverything}
  & 15.1 & 21.8 & 83.1 & 24.0 & 33.4 & 90.3 & 16.9 & 26.4 & \tfobest{86.0} & 18.7 & 27.2 & 86.5 \\
TrackCraft3R~\cite{nam2026trackcraft3r}$^{\dagger}$
  & 5.8 & 9.8 & 80.7 & 22.8 & 33.2 & 82.7 & 13.3 & 21.1 & 77.3 & 14.0 & 21.4 & 80.2 \\
\midrule
SpatialTrackerV2~\cite{xiao2025spatialtracker}
  & 17.7 & 26.3 & 81.5 & 22.5 & 31.5 & 80.3 & 16.2 & 25.2 & 81.6 & 18.8 & 27.7 & 81.1 \\
\quad\textbf{+ Ours}
  & \tfosecond{22.3\tfogainup{+4.6}} & \tfosecond{33.3\tfogainup{+7.0}} & 81.5 & 22.0\tfogaindown{$-$0.5} & 36.4\tfogainup{+4.9} & 80.3 & 18.4\tfogainup{+2.2} & 27.3\tfogainup{+2.1} & 81.6 & 20.9\tfogainup{+2.1} & 32.3\tfogainup{+4.6} & 81.1 \\
\cmidrule{1-13}
CoTracker3 + MegaSaM~\cite{li2025megasam}
  & 14.8 & 21.8 & 85.3 & 22.9 & 31.9 & \tfobest{93.5} & 16.6 & 26.1 & 83.1 & 18.1 & 26.6 & \tfosecond{87.3} \\
\quad\textbf{+ Ours}
  & 19.4\tfogainup{+4.6} & 27.9\tfogainup{+6.1} & 85.3 & 29.7\tfogainup{+6.8} & 40.1\tfogainup{+8.2} & \tfobest{93.5} & 22.0\tfogainup{+5.4} & 31.2\tfogainup{+5.1} & 83.1 & 23.7\tfogainup{+5.6} & 33.1\tfogainup{+6.5} & \tfosecond{87.3} \\
\cmidrule{1-13}
DELTAv2~\cite{ngo2025deltav2}
  & 18.8 & 27.3 & 84.8 & 20.6 & 28.7 & 88.1 & 17.4 & 28.8 & 74.7 & 18.9 & 28.3 & 82.5 \\
\quad + our depth
  & 17.2\tfogaindown{$-$1.6} & 25.4\tfogaindown{$-$1.9} & \tfobest{86.2} & 28.8\tfogainup{+8.2} & 38.6\tfogainup{+9.9} & 89.8 & 21.0\tfogainup{+3.6} & 32.3\tfogainup{+3.5} & 80.9 & 22.4\tfogainup{+3.5} & 32.1\tfogainup{+3.8} & 85.6 \\
\quad\textbf{+ Ours}
  & \tfobest{24.9\tfogainup{+7.7}} & \tfobest{35.2\tfogainup{+9.8}} & \tfobest{86.2} & 30.3\tfogainup{+1.5} & 41.3\tfogainup{+2.7} & 89.8 & \tfosecond{22.9\tfogainup{+1.9}} & \tfobest{34.2\tfogainup{+1.9}} & 80.9 & \tfosecond{26.0\tfogainup{+3.6}} & \tfobest{36.9\tfogainup{+4.8}} & 85.6 \\
\cmidrule{1-13}
TAPIP3D~\cite{zhang2026tapip3d}
  & 13.6 & 19.9 & 81.3 & 24.4 & 33.8 & 92.6 & 17.2 & 26.6 & 84.9 & 18.4 & 26.8 & 86.3 \\
\quad + our depth \& poses
  & 17.2\tfogainup{+3.6} & 25.4\tfogainup{+5.5} & \tfosecond{85.5} & \tfosecond{33.2\tfogainup{+8.8}} & \tfosecond{44.2\tfogainup{+10.4}} & \tfosecond{93.3} & 21.7\tfogainup{+4.5} & 32.1\tfogainup{+5.5} & \tfosecond{85.6} & 24.0\tfogainup{+5.6} & 33.9\tfogainup{+7.1} & \tfobest{88.1} \\
\quad\textbf{+ Ours}
  & 21.9\tfogainup{+4.7} & 31.1\tfogainup{+5.7} & \tfosecond{85.5} & \tfobest{33.5\tfogainup{+0.3}} & \tfobest{44.5\tfogainup{+0.3}} & \tfosecond{93.3} & \tfobest{23.0\tfogainup{+1.3}} & \tfosecond{33.6\tfogainup{+1.5}} & \tfosecond{85.6} & \tfobest{26.1\tfogainup{+2.1}} & \tfosecond{36.4\tfogainup{+2.5}} & \tfobest{88.1} \\
\bottomrule
\end{tabular*}\vspace{-10pt}
\label{tab:tapvid3d}
\end{table*}

\begin{figure}[hbt]
  \centering
  \includegraphics[width=\linewidth]{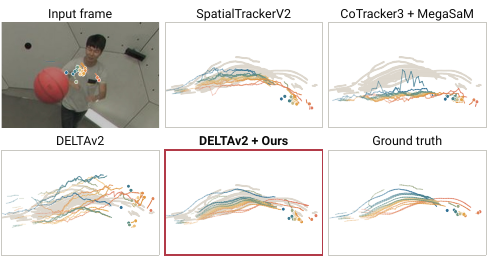}\vspace{-10pt}
  \caption{
  \textbf{Qualitative comparison on TAP-Vid-3D, PStudio~\cite{koppula2024tapvid3d,joo_iccv_2015}, top view.}
  The camera is static, so depth error does not show in the image; the 3D tracks are seen from above, with the ground-truth trails in grey under every method.
  }
  \label{fig:qual_pstudio}\vspace{-10pt}
\end{figure}

\paragrapht{Depth motion from 2D.}
Static anchoring and rigid-motion fitting may leave residual errors in camera-axis motion.
Under the shared rigid-motion approximation, changes in an object's apparent 2D extent provide additional cues for its relative depth motion.
We therefore adjust each group's camera-space trajectory by
\begin{equation}
    \hat{\mathbf{X}}_{i,t}^{c\prime}
    = \hat{\mathbf{X}}_{i,t}^{c}
    + (\lambda_t-1)\bar{\mathbf{c}}_t,
    \label{eq:depth_motion}
\end{equation}
where $\bar{\mathbf{c}}_t$ is the group centroid and $\lambda_t$ adjusts group depth motion while preserving relative 3D positions.
We estimate $\lambda_t$ from 2D reprojection errors, followed by temporal smoothing and mean log-scale normalization.

Overall, TrackOpt formulates a lightweight scene-specific optimization that leverages geometric redundancy in videos to refine pretrained 3D trajectories.
Combining static world consistency with shared object motion constrains depth errors that are difficult to resolve from individual trajectories.
This improves 3D tracking without modifying or retraining the underlying tracker.

\begin{figure*}[t]
  \centering
    \includegraphics[width=\linewidth]{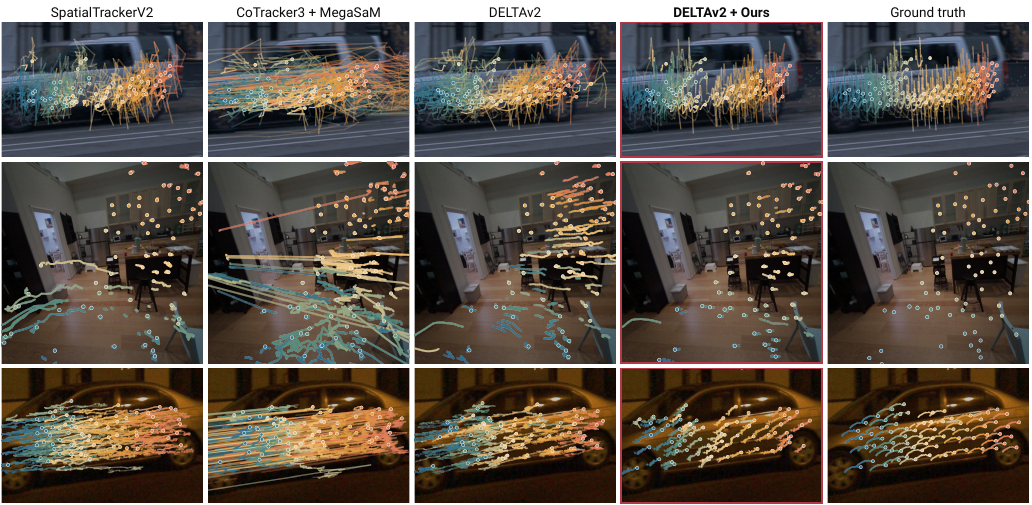}\vspace{-10pt}
    \caption{
    \textbf{Qualitative comparison on TAP-Vid-3D \texttt{minival}} (PStudio: \cref{fig:qual_pstudio}).
    3D trajectory trails are visualized using ground-truth camera poses, viewed from the current frame. Static points appear stationary when their depths remain temporally consistent.
    }

  \label{fig:qual_tapvid}\vspace{-8pt}
\end{figure*}

\ifdefined\cellcolor\else\errmessage{table needs \string\usepackage{colortbl} in the preamble}\fi

\definecolor{tfobestbg}{rgb}{0.934,0.830,0.842}
\definecolor{tfosecondbg}{rgb}{0.970,0.938,0.943}
\definecolor{tfoup}{rgb}{0.267,0.418,0.368}
\definecolor{tfodown}{rgb}{0.659,0.359,0.279}
\definecolor{tfozero}{rgb}{0.541,0.537,0.518}
\providecommand{\tfobest}[1]{\cellcolor{tfobestbg}{#1}}
\providecommand{\tfosecond}[1]{\cellcolor{tfosecondbg}{#1}}
\providecommand{\tfoshowgain}{1}
\providecommand{\tfogainup}[1]{\ifnum\tfoshowgain=1\,{\tiny\color{tfoup}#1}\fi}
\providecommand{\tfogaindown}[1]{\ifnum\tfoshowgain=1\,{\tiny\color{tfodown}#1}\fi}
\providecommand{\tfogainzero}[1]{\ifnum\tfoshowgain=1\,{\tiny\color{tfozero}#1}\fi}
\providecommand{\tfomissing}{-}

\begin{table*}[t]
\centering
\begin{minipage}[t]{0.57\linewidth}
\vspace{0pt}
\centering
\captionof{table}{
    \textbf{3D point tracking on HOT3D videos~\cite{banerjee2025hot3d}.}
    Metrics as in Tab.~\ref{tab:tapvid3d}; all methods were run by us with the ground-truth intrinsics.
    \emph{+ our depth (\& poses)}, \textbf{+ Ours} and CoTracker3 + MegaSaM as in Tab.~\ref{tab:tapvid3d}.
    \ifnum\tfoshowgain=1 Small numbers give the change over the row above. \fi
    $^{\dagger}$TrackCraft3R is run as in Tab.~\ref{tab:tapvid3d}.
}\vspace{-10pt}
{\footnotesize\tabcolsep=0.1em
\begin{tabular*}{\linewidth}{@{\extracolsep{\fill}}l ccc}
\toprule
\multirow{2}[2]{*}{\textbf{Method}} & \multicolumn{3}{c}{\textbf{HOT3D}} \\
\cmidrule(lr){2-4}
 & AJ~$\uparrow$ & $\text{APD}_{3D}$~$\uparrow$ & OA~$\uparrow$ \\
\midrule
MoSE3~\cite{cheng2026mose3}
  & 22.6 & 38.9 & 76.6 \\
Any4D~\cite{karhade2025any4d}
  & 10.6 & 20.4 & 71.2 \\
4RC~\cite{luo20264rc}
  & 16.2 & 28.6 & 73.1 \\
OmniX~\cite{jiang2026omnix}
  & 20.4 & 35.3 & 73.2 \\
Point4D~\cite{jeon2026point4d}
  & 4.1 & 9.6 & 61.4 \\
TrackEverything~\cite{jain2026trackeverything}
  & 21.2 & 35.8 & 78.4 \\
TrackCraft3R~\cite{nam2026trackcraft3r}$^{\dagger}$
  & 16.5 & 29.8 & 72.1 \\
\midrule
SpatialTrackerV2~\cite{xiao2025spatialtracker}
  & 23.1 & 38.0 & 81.1 \\
\quad\textbf{+ Ours}
  & 27.0\tfogainup{+3.9} & 43.2\tfogainup{+5.2} & 81.1 \\
\cmidrule{1-4}
CoTracker3 + MegaSaM~\cite{li2025megasam}
  & 23.0 & 36.5 & \tfosecond{82.1} \\
\quad\textbf{+ Ours}
  & 27.5\tfogainup{+4.5} & 42.3\tfogainup{+5.8} & \tfosecond{82.1} \\
\cmidrule{1-4}
DELTAv2~\cite{ngo2025deltav2}
  & 19.1 & 31.9 & 80.7 \\
\quad + our depth
  & 28.3\tfogainup{+9.2} & 44.0\tfogainup{+12.1} & \tfobest{82.2} \\
\quad\textbf{+ Ours}
  & \tfobest{30.9\tfogainup{+2.6}} & \tfobest{47.9\tfogainup{+3.9}} & \tfobest{82.2} \\
\cmidrule{1-4}
TAPIP3D~\cite{zhang2026tapip3d}
  & 21.9 & 36.2 & 79.2 \\
\quad + our depth \& poses
  & 27.6\tfogainup{+5.7} & 44.3\tfogainup{+8.1} & 80.9 \\
\quad\textbf{+ Ours}
  & \tfosecond{29.8\tfogainup{+2.2}} & \tfosecond{47.6\tfogainup{+3.3}} & 80.9 \\
\bottomrule
\end{tabular*}}\vspace{-10pt}
\label{tab:heldout}
\end{minipage}\hfill
\begin{minipage}[t]{0.40\linewidth}
\vspace{0pt}
\centering
\includegraphics[width=\linewidth]{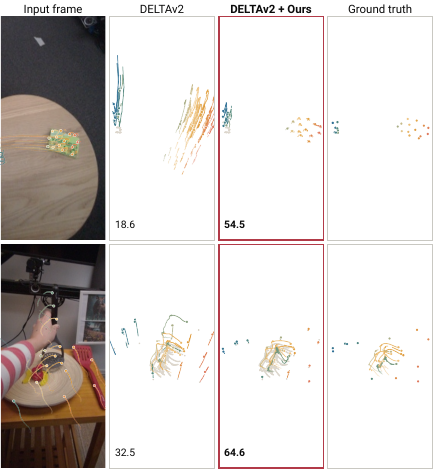}\vspace{-10pt}
\captionof{figure}{
\textbf{Qualitative results on HOT3D~\cite{banerjee2025hot3d}.}
    Seen from above in the first frame's camera (depth up), the ground-truth tracks in grey under each method; numbers give the clip $\text{APD}_{3D}$.
}
\label{fig:heldout_qual}\vspace{-10pt}
\end{minipage}
\end{table*}

\section{Experiments}
\label{sec:experiments}

We evaluate TrackOpt across diverse pretrained 3D trackers~\cite{ngo2025deltav2,xiao2025spatialtracker,zhang2026tapip3d} to assess its generality. We further analyze tracking accuracy and the geometric constraints underlying refinement on real-world datasets~\cite{koppula2024tapvid3d, banerjee2025hot3d, rockwell2025dynpose}.

\subsection{Experimental setup}
\label{sec:exp_setup}

\paragraph{Datasets and metrics.}
We evaluate TrackOpt on TAP-Vid-3D~\cite{koppula2024tapvid3d} \texttt{minival} (DriveTrack, ADT, and PStudio) and HOT3D~\cite{banerjee2025hot3d}, adapting the latter for 3D tracking evaluation (see Supp.~\suppref{A}).
We report Average Jaccard (AJ), Average Position Accuracy ($\mathrm{APD}_{3D}$), and Occlusion Accuracy (OA) using ground-truth intrinsics, under the official camera-coordinate protocol with median depth scaling.
For DynPose-100K~\cite{rockwell2025dynpose} qualitative results, we use intrinsics, depth, and camera poses estimated primarily by Depth Anything 3~\cite{depthanything3} and MoGe-3~\cite{kong2026moge3}.

\paragrapht{Baselines and implementation.}
We evaluate recent 3D point trackers~\cite{ngo2025deltav2,zhang2026tapip3d,xiao2025spatialtracker,cheng2026mose3} and 4D reconstruction methods~\cite{karhade2025any4d,luo20264rc,jiang2026omnix,jeon2026point4d} with ground-truth intrinsics.
For DELTAv2 and TAPIP3D, we replace their input depth with aligned Depth Anything 3~\cite{depthanything3} and MoGe-3~\cite{kong2026moge3} predictions averaged in log space, also updating camera poses for TAPIP3D.
We separately report improvements from initialization and geometric refinement.
SpatialTrackerV2 retains its original predictions.
To test whether video-based depth estimation alone resolves temporal tracking errors, we additionally evaluate CoTracker3~\cite{karaev2024cotracker3} lifted to 3D using MegaSaM~\cite{li2025megasam} depth.
Refinement uses multiple depth hypotheses, estimated camera poses, video-consistent SAM3~\cite{carion2025sam3segmentconcepts} masks, and support tracks for sparse tracking. Additional ablations in Supp.~\suppref{D} demonstrate robustness to these auxiliary inputs (masks, depths).
Evaluation protocols, implementation settings, and runtime details are provided in Supp.~\suppref{A}, \suppref{B} and~\suppref{E}.

\begin{figure*}[t]
  \centering
  \includegraphics[width=\textwidth]{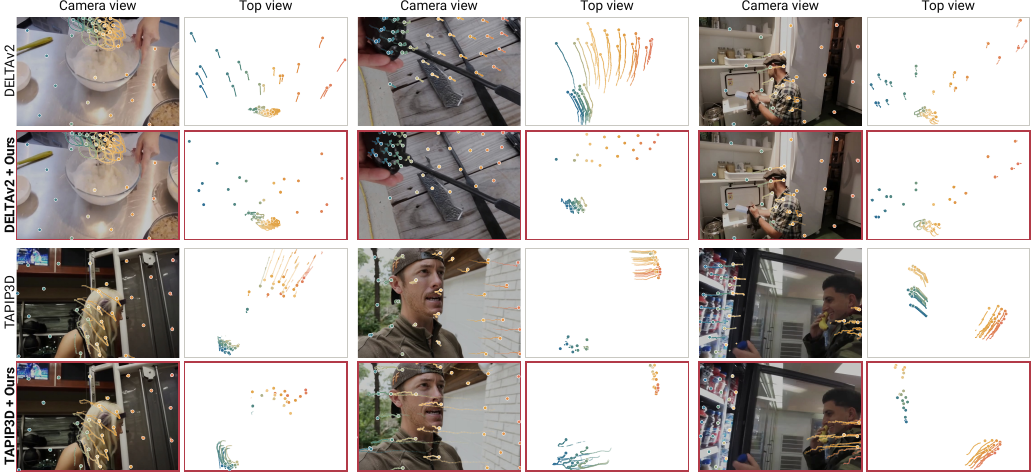}\vspace{-10pt}
  \caption{\textbf{Qualitative comparisons with baseline trackers~\cite{ngo2025deltav2, zhang2026tapip3d} on In-the-wild videos from Dynpose-100K~\cite{rockwell2025dynpose}.} 3D tracks of the past frames seen from the shown frame (camera view) and from above (top view; image $x$ to the right, depth upward). Both trackers run in their released settings; DELTAv2~\cite{ngo2025deltav2} predicts no camera poses, so its tracks are placed with our poses.}
  \label{fig:qual_wild}\vspace{-10pt}
\end{figure*}

\subsection{Refining off-the-shelf 3D point trackers}
\label{sec:exp_comparison}

\paragrapht{Can existing trackers be improved without retraining?}
Tab.~\ref{tab:tapvid3d} compares TrackOpt against recent methods on TAP-Vid-3D~\cite{koppula2024tapvid3d}.
Our full pipeline improves DELTAv2 from 28.3 to 36.9 APD and TAPIP3D from 26.8 to 36.4, combining improved depth initialization with geometric refinement.
Notably, TrackOpt improves CoTracker3 + MegaSaM by 6.5 APD points, demonstrating that geometric refinement provides additional benefits even with video-based depth estimation.
TrackOpt also improves SpatialTrackerV2 directly from its original predictions by 4.6 APD on average and up to 7.0 on DriveTrack.
Figs.~\ref{fig:qual_pstudio} and \ref{fig:qual_tapvid} show reduced depth drift and more consistent trajectories while preserving complex motion patterns, including articulated human motion, despite our rigid-motion approximation.
Additional results are provided in Supp.~\suppref{C} and \suppref{F}. 

\paragrapht{Does refinement generalize across diverse scenarios?}
Tab.~\ref{tab:heldout} evaluates TrackOpt on HOT3D~\cite{banerjee2025hot3d}.
Our full pipeline improves DELTAv2 and TAPIP3D by 16.0 and 11.4 APD points, while refinement alone adds 3.9 and 3.3 points, respectively.
Refinement also improves CoTracker3 + MegaSaM and SpatialTrackerV2 by 5.8 and 5.2 points, demonstrating benefits across tracking and depth estimation strategies.
Qualitative results on HOT3D (Fig.~\ref{fig:heldout_qual}) and DynPose-100K~\cite{rockwell2025dynpose} (Fig.~\ref{fig:qual_wild}) show improvements under challenging camera motion. Given precomputed auxiliary inputs, TrackOpt refines a 50-frame video in approximately 17 seconds. Runtime analysis and further results across diverse domains are provided in Supp.~\suppref{E} and \suppref{F}, respectively.

\ifdefined\cellcolor\else\errmessage{table needs \string\usepackage{colortbl} in the preamble}\fi
\definecolor{tfobestbg}{rgb}{0.934,0.830,0.842}
\definecolor{tfosecondbg}{rgb}{0.970,0.938,0.943}
\definecolor{tfoup}{rgb}{0.267,0.418,0.368}
\definecolor{tfodown}{rgb}{0.659,0.359,0.279}
\definecolor{tfozero}{rgb}{0.541,0.537,0.518}
\providecommand{\tfobest}[1]{\cellcolor{tfobestbg}{#1}}
\providecommand{\tfosecond}[1]{\cellcolor{tfosecondbg}{#1}}
\providecommand{\tfoshowgain}{1}
\providecommand{\tfogainup}[1]{\ifnum\tfoshowgain=1\,{\tiny\color{tfoup}#1}\fi}
\providecommand{\tfogaindown}[1]{\ifnum\tfoshowgain=1\,{\tiny\color{tfodown}#1}\fi}
\providecommand{\tfogainzero}[1]{\ifnum\tfoshowgain=1\,{\tiny\color{tfozero}#1}\fi}
\providecommand{\tfomissing}{-}

\begin{table}[t]
\centering
\caption{
\textbf{Component ablation on TAP-Vid-3D \texttt{minival}.}
$\mathrm{APD}_{3D}$ ($\times100$) using DELTAv2 with our teacher depth and camera poses.
Further ablations are provided in Supp.~\suppref{D}.
}
\vspace{-10pt}
\footnotesize
\tabcolsep=0.1em
\begin{tabular*}{\linewidth}{@{\extracolsep{\fill}}l cccc}
\toprule
\textbf{Configuration} & DriveTrack & ADT & PStudio & Avg. \\
\midrule
DELTAv2$^{\dagger}$ (input) & 25.4 & 38.6 & 32.3 & 32.1 \\
\midrule
+ depth fusion & 28.1 & 37.5 & 30.4 & 32.0\tfogaindown{$-$0.1} \\
+ tubelet RANSAC & 29.5 & 40.1 & 32.9 & 34.2\tfogainup{+2.2} \\
+ static world anchoring & 35.2 & 41.3 & 32.8 & 36.4\tfogainup{+2.2} \\
\rowcolor{tfobestbg}[0pt][\tabcolsep]
+ depth motion from 2D & 35.2 & 41.3 & 34.2 & 36.9\tfogainup{+0.5} \\
\bottomrule
\end{tabular*}\vspace{-10pt}
\label{tab:ablation}
\end{table}

\ifdefined\cellcolor\else\errmessage{table needs \string\usepackage{colortbl} in the preamble}\fi
\definecolor{tfobestbg}{rgb}{0.934,0.830,0.842}
\definecolor{tfosecondbg}{rgb}{0.970,0.938,0.943}
\definecolor{tfoup}{rgb}{0.267,0.418,0.368}
\definecolor{tfodown}{rgb}{0.659,0.359,0.279}
\definecolor{tfozero}{rgb}{0.541,0.537,0.518}
\providecommand{\tfobest}[1]{\cellcolor{tfobestbg}{#1}}
\providecommand{\tfosecond}[1]{\cellcolor{tfosecondbg}{#1}}
\providecommand{\tfoshowgain}{1}
\providecommand{\tfogainup}[1]{\ifnum\tfoshowgain=1\,{\tiny\color{tfoup}#1}\fi}
\providecommand{\tfogaindown}[1]{\ifnum\tfoshowgain=1\,{\tiny\color{tfodown}#1}\fi}
\providecommand{\tfogainzero}[1]{\ifnum\tfoshowgain=1\,{\tiny\color{tfozero}#1}\fi}
\providecommand{\tfomissing}{-}

\begin{table}[t]
\centering
\caption{
\textbf{Static vs. dynamic 3D tracking.}
$\mathrm{APD}_{3D}$ ($\times100$) on static and moving-object tracks in ADT and HOT3D clips containing both.
Motion is determined from ground truth (ADT: world-space displacement; HOT3D: object displacement $>2$\,cm).
Depth scaling follows Tab.~\ref{tab:tapvid3d}; configurations follow Tabs.~\ref{tab:tapvid3d} and~\ref{tab:heldout}.
Small numbers indicate changes from the preceding row.
}\vspace{-10pt}
\footnotesize
\tabcolsep=0.1em
\begin{tabular*}{\linewidth}{@{\extracolsep{\fill}}l cc cc}
\toprule
\multirow{2}[2]{*}{\textbf{Method}} & \multicolumn{2}{c}{\textbf{ADT} {\tiny(39 clips)}} & \multicolumn{2}{c}{\textbf{HOT3D} {\tiny(49 clips)}} \\
\cmidrule(lr){2-3}\cmidrule(lr){4-5}
 & Static & Dynamic & Static & Dynamic \\
\midrule
MoSE3~\cite{cheng2026mose3}
  & 26.9 & 7.6 & 46.2 & 18.7 \\
TrackEverything~\cite{jain2026trackeverything}
  & 34.7 & 9.4 & 41.6 & 18.8 \\
SpatialTrackerV2~\cite{xiao2025spatialtracker}
  & 33.2 & 16.1 & 45.0 & 20.9 \\
\midrule
DELTAv2~\cite{ngo2025deltav2}
  & 30.8 & 9.6 & 34.8 & 21.6 \\
\quad + our depth
  & 40.7\tfogainup{+9.9} & 14.1\tfogainup{+4.5} & 50.5\tfogainup{+15.7} & 26.5\tfogainup{+4.9} \\
\quad\textbf{+ Ours}
  & 44.4\tfogainup{+3.7} & 15.3\tfogainup{+1.2} & \tfobest{55.3\tfogainup{+4.8}} & \tfosecond{27.7\tfogainup{+1.2}} \\
\cmidrule{1-5}
TAPIP3D~\cite{zhang2026tapip3d}
  & 34.9 & 11.4 & 41.9 & 20.1 \\
\quad + our depth \& poses
  & \tfobest{46.9\tfogainup{+12.0}} & \tfosecond{17.3\tfogainup{+5.9}} & 51.2\tfogainup{+9.3} & 27.0\tfogainup{+6.9} \\
\quad\textbf{+ Ours}
  & \tfosecond{46.5\tfogaindown{$-$0.4}} & \tfobest{17.7\tfogainup{+0.4}} & 54.6\tfogainup{+3.4} & \tfobest{27.8\tfogainup{+0.8}} \\
\bottomrule
\end{tabular*}\vspace{-10pt}
\label{tab:static_dynamic}
\end{table}

\subsection{Ablation and analysis}
\label{sec:exp_analysis}

\paragrapht{Which components contribute to refinement?}
Tab.~\ref{tab:ablation} evaluates each refinement component using a fixed teacher-depth initialization.
Depth fusion alone has little effect, whereas group-wise tubelet fitting improves average APD from 32.0 to 34.2.
Static world anchoring further increases APD to 36.4, and 2D-based depth-motion correction improves PStudio, yielding 36.9 overall.
These results demonstrate the complementary contributions of shared object motion and static geometric constraints.

\begin{figure}[t]
  \centering
    \includegraphics[width=\linewidth]{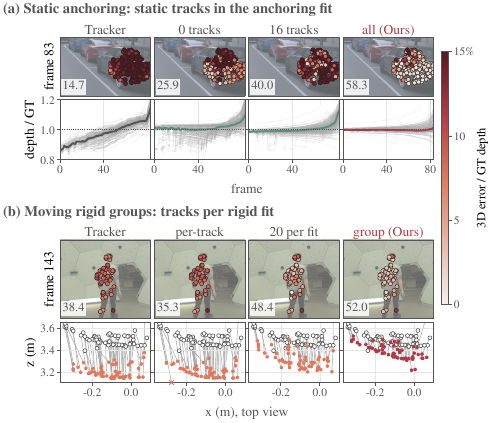}\vspace{-10pt}
\caption{
\textbf{Effect of geometric redundancy.}
(a) Static anchoring improves with more static tracks, reducing depth inconsistencies across frames.
(b) Group-wise fitting exploits shared object motion to refine dynamic trajectories beyond independent per-track fitting.
Numbers indicate $\mathrm{APD}_{3D}$ ($\times100$).
}

  \label{fig:redundancy}\vspace{-10pt}
\end{figure}

\ifdefined\cellcolor\else\errmessage{table needs \string\usepackage{colortbl} in the preamble}\fi

\definecolor{tfobestbg}{rgb}{0.934,0.830,0.842}
\definecolor{tfosecondbg}{rgb}{0.970,0.938,0.943}
\definecolor{tfoup}{rgb}{0.267,0.418,0.368}
\definecolor{tfodown}{rgb}{0.659,0.359,0.279}
\definecolor{tfozero}{rgb}{0.541,0.537,0.518}
\providecommand{\tfobest}[1]{\cellcolor{tfobestbg}{#1}}
\providecommand{\tfosecond}[1]{\cellcolor{tfosecondbg}{#1}}
\providecommand{\tfoshowgain}{1}
\providecommand{\tfogainup}[1]{\ifnum\tfoshowgain=1\,{\tiny\color{tfoup}#1}\fi}
\providecommand{\tfogaindown}[1]{\ifnum\tfoshowgain=1\,{\tiny\color{tfodown}#1}\fi}
\providecommand{\tfogainzero}[1]{\ifnum\tfoshowgain=1\,{\tiny\color{tfozero}#1}\fi}
\providecommand{\tfomissing}{-}

\begin{table}[hbt]
\centering
\caption{
    \textbf{Comparison between per-track vs.\ group fits.}
    $\text{APD}_{3D}$ ($\times 100$, all queries) on TAP-Vid-3D \texttt{minival}, DELTAv2~\cite{ngo2025deltav2} input with our teacher depth
    and camera poses, before and after static anchoring. Each track fitted alone (3D B-spline: a one-track tubelet) vs.\ one fit per group.
    DT: DriveTrack, PS: PStudio.
}\vspace{-10pt}
\footnotesize
\tabcolsep=0.05em
\begin{tabular*}{\linewidth}{@{\extracolsep{\fill}}l cccc cccc}
\toprule
\multirow{2}[2]{*}{\textbf{Depth along a track}} & \multicolumn{4}{c}{Before anchoring} & \multicolumn{4}{c}{After anchoring} \\
\cmidrule(lr){2-5}\cmidrule(lr){6-9}
 & DT & ADT & PS & Avg. & DT & ADT & PS & Avg. \\
\midrule
Tracker output
  & 25.4 & 38.6 & \tfosecond{32.3} & 32.1 & -- & -- & -- & -- \\
\multicolumn{9}{@{}l}{\hspace{0.5em}\textit{Per-track}} \\
\hspace{1em}Robust depth fusion
  & 28.1 & 37.5 & 30.4 & 32.0 & 31.0 & 38.1 & 30.4 & 33.2 \\
\hspace{1em}Log-depth curve
  & 28.3 & 38.8 & 31.1 & 32.8 & 30.9 & 38.9 & 31.1 & 33.7 \\
\hspace{1em}3D B-spline
  & 29.6 & 40.6 & 30.2 & 33.5 & \tfosecond{34.1} & 40.3 & 30.1 & 34.9 \\
\multicolumn{9}{@{}l}{\hspace{0.5em}\textit{Shared across a group}} \\
\hspace{1em}Tubelets (Ours)
  & 31.0 & \tfobest{41.7} & \tfobest{34.2} & \tfosecond{35.7} & \tfobest{35.2} & \tfosecond{41.3} & \tfobest{34.2} & \tfobest{36.9} \\
\bottomrule
\end{tabular*}\vspace{-10pt}
\label{tab:pertrack}
\end{table}

\paragrapht{Does refinement benefit both static and dynamic points?}
A natural concern is whether group-wise rigid-motion fitting can improve tracks on non-rigid objects.
To assess this, Tab.~\ref{tab:static_dynamic} evaluates static and dynamic points in ADT and HOT3D, with HOT3D predominantly featuring articulated hands.
While gains are larger for static points, refinement also improves dynamic tracking across both datasets.
TAPIP3D shows a slight decline on ADT static points ($-0.4$), which may reflect its already consistent static geometry from pose-conditioned world-space tracking.

\paragrapht{Does geometric redundancy improve refinement?}
Tab.~\ref{tab:pertrack} shows that group-wise tubelet fitting outperforms independent depth smoothing and per-track 3D B-splines, demonstrating cross-track consistency beyond temporal regularization.
The gains persist on PStudio despite articulated motions.
Fig.~\ref{fig:redundancy} examines how shared observations affect refinement.
For static anchoring, more static tracks improve APD and reduce residual depth error from 9--15\% to approximately 2\% in the illustrated DriveTrack sequence.
For dynamic objects, fitting more tracks jointly improves APD and reduces depth error from roughly 30 to 11\,cm.
These results support the role of shared geometric constraints in correcting trajectory errors.

\ifdefined\cellcolor\else
  \errmessage{table needs \string\usepackage{colortbl} in the preamble}
\fi

\definecolor{tfobestbg}{rgb}{0.934,0.830,0.842}
\definecolor{tfosecondbg}{rgb}{0.970,0.938,0.943}
\definecolor{tfoup}{rgb}{0.267,0.418,0.368}
\definecolor{tfodown}{rgb}{0.659,0.359,0.279}
\definecolor{tfozero}{rgb}{0.541,0.537,0.518}

\providecommand{\tfobest}[1]{\cellcolor{tfobestbg}{#1}}
\providecommand{\tfosecond}[1]{\cellcolor{tfosecondbg}{#1}}

\providecommand{\tfoshowgain}{1}
\providecommand{\tfogainup}[1]{%
  \ifnum\tfoshowgain=1\,{\tiny\color{tfoup}#1}\fi}
\providecommand{\tfogaindown}[1]{%
  \ifnum\tfoshowgain=1\,{\tiny\color{tfodown}#1}\fi}
\providecommand{\tfogainzero}[1]{%
  \ifnum\tfoshowgain=1\,{\tiny\color{tfozero}#1}\fi}
\providecommand{\tfomissing}{-}

\ifdefined\subcaption\else
  \errmessage{table needs \string\usepackage{subcaption} in the preamble}
\fi

\definecolor{tfodeltapos}{rgb}{0.698,0.227,0.282}
\definecolor{tfodeltaneg}{rgb}{0.545,0.475,0.396}

\providecommand{\tfodeltaup}[1]{{\color{tfodeltapos}#1}}
\providecommand{\tfodeltadown}[1]{{\color{tfodeltaneg}#1}}
\providecommand{\tfodeltazero}[1]{{\color{tfodeltaneg}#1}}
\providecommand{\tfoshownoiseaug}{1}

\begin{table}[t]
\centering

\caption{
\textbf{Can additional training replace refinement?}
$\mathrm{APD}_{3D}$ ($\times100$) on TAP-Vid-3D \texttt{minival} with DELTAv2~\cite{ngo2025deltav2} using our teacher depth and camera poses.
Tracker and $+$Ours indicate performance before and after refinement; $\Delta$ reports gains with clip-bootstrap 95\% confidence intervals.
(a) Fine-tuning on Kubric~\cite{greff2021kubric} and 500 in-the-wild videos with raw TAPIP3D~\cite{zhang2026tapip3d} or refined pseudo-labels; $^{\ddagger}$ uses refined depth for training and evaluation.
(b) Default depth augmentation (A0), frame-independent noise (A1), and temporally correlated drift (A2).
}
\label{tab:learn_refine}
\vspace{-10pt}

\footnotesize
\tabcolsep=0.05em

\begin{minipage}{\linewidth}
\centering

\begin{tabular*}{\linewidth}{@{\extracolsep{\fill}}l ccc}
\toprule
\multirow{2}[2]{*}{\textbf{DELTAv2$^{\dagger}$ training}}
  & \multicolumn{3}{c}{$\text{APD}_{3D}$~$\uparrow$} \\
\cmidrule(lr){2-4}
  & Tracker & + Ours & $\Delta$ {\tiny(95\,\% CI)} \\
\midrule

Pre-trained (released)
  & 32.1 & 36.9
  & \tfodeltaup{+4.8}\,{\tiny[+3.5, +6.2]} \\

\multicolumn{4}{@{}l}{%
  \hspace{0.5em}\textit{Fine-tuned on}} \\

\hspace{1em}Kubric only
  & 32.2 & 36.6
  & \tfodeltaup{+4.3}\,{\tiny[+3.0, +5.7]} \\

\hspace{1em}+ 500 videos, raw labels
  & 33.6 & 37.5
  & \tfodeltaup{+4.0}\,{\tiny[+2.7, +5.3]} \\

\hspace{1em}+ 500 videos, our labels
  & 33.5 & 37.7
  & \tfodeltaup{+4.1}\,{\tiny[+2.8, +5.6]} \\

\hspace{2em}+ refined depth input$^{\ddagger}$
  & 36.3 & 37.4
  & \tfodeltaup{+1.1}\,{\tiny[+0.5, +1.7]} \\

\bottomrule
\end{tabular*}

\par\vspace{0pt}
\subcaption{Fine-tuning on in-the-wild videos}
\label{tab:learn_refine_data}
\vspace{-8pt}
\end{minipage}

\ifnum\tfoshownoiseaug=1

\par\medskip

\begin{minipage}{\linewidth}
\centering

\begin{tabular*}{\linewidth}{@{\extracolsep{\fill}}l ccc}
\toprule
\multirow{2}[2]{*}{\textbf{Depth noise in training}}
  & \multicolumn{3}{c}{$\text{APD}_{3D}$~$\uparrow$} \\
\cmidrule(lr){2-4}
  & Tracker & + Ours & $\Delta$ {\tiny(95\,\% CI)} \\
\midrule

A0: default augmentation
  & 32.1 & 36.4
  & \tfodeltaup{+4.3}\,{\tiny[+3.0, +5.7]} \\

A1: per-frame depth noise
  & 32.3 & 36.4
  & \tfodeltaup{+4.1}\,{\tiny[+2.8, +5.5]} \\

A2: drifting depth noise
  & 32.1 & 36.3
  & \tfodeltaup{+4.2}\,{\tiny[+3.0, +5.3]} \\

\bottomrule
\end{tabular*}

\par\vspace{0pt}
\subcaption{Depth-noise augmentation (Kubric only)}
\label{tab:noise_aug}
\vspace{-8pt}
\end{minipage}

\fi

\vspace{-8pt}
\end{table}

\paragrapht{Can additional training replace refinement?}
Tab.~\ref{tab:learn_refine} examines whether additional training can reduce the need for post-hoc refinement.
In (a), fine-tuning with refined pseudo-labels yields similar performance to raw labels (33.5 vs. 33.6 APD), suggesting that geometric corrections from scene-specific optimization are not readily transferred to the tracker through training.
Using refined depth as input raises performance to 36.3 APD, yet TrackOpt further improves it by 1.1 points.
In (b), neither frame-independent noise nor temporally correlated drift augmentation substantially improves tracking over default augmentation, while refinement adds 4.1--4.3 points.
These results highlight the complementary role of scene-specific optimization.
Further analyses are provided in Supp.~\suppref{D}.

\section{Conclusion and limitations}
We presented TrackOpt, a training-free framework that refines 3D point tracks by exploiting geometric redundancy from static observations and shared object motion.
Our approach reduces temporal depth inconsistencies through scene-specific optimization, achieving consistent improvements across diverse trackers without retraining. 

Although TrackOpt shows robustness to moderate errors in auxiliary depth and camera-pose estimates (see Supp.~\suppref{G}), severe geometric inaccuracies may still limit refinement.
Additional gains may also be limited when the tracker already provides accurate and consistent geometry.
Nevertheless, our results demonstrate the effectiveness of post-hoc geometric refinement across diverse real-world scenarios.

\section*{LLM Usage Statement}
We used ChatGPT (OpenAI) and Claude (Anthropic) to polish author-written text and assist with code generation, editing, execution, and figure preparation. ChatGPT was also selectively used to generate object lists for SAM 3 during experiments. No LLM or AI tool was used to collect citations or generate research ideas, hypotheses, claims, or conclusions. All LLM-assisted outputs were reviewed and verified by the authors, who take full responsibility for the content of this submission.

{
    \small
    \bibliographystyle{ieeenat_fullname}
    \bibliography{main}

@String(CVPR= {IEEE Conf. Comput. Vis. Pattern Recog.})

@String(ICCV= {Int. Conf. Comput. Vis.})

@String(ECCV= {Eur. Conf. Comput. Vis.})

@String(AAAI = {AAAI})

@String(CVPR  = {CVPR})

@String(ICCV  = {ICCV})

@String(ECCV  = {ECCV})

@inproceedings{pointodyssey,
    author = {Yang Zheng and Adam W. Harley and Bokui Shen and Gordon Wetzstein and Leonidas J. Guibas},
    title = {PointOdyssey: A Large-Scale Synthetic Dataset for Long-Term Point Tracking},
    booktitle = {ICCV},
    year = {2023}
}

@inproceedings{koppula2024tapvid3d,
   title={TAPVid-3D: A Benchmark for Tracking Any Point in 3D},
   author={Skanda Koppula and Ignacio Rocco and Yi Yang and Joe Heyward and João Carreira and Andrew Zisserman and Gabriel Brostow and Carl Doersch},
   booktitle={NeurIPS},
   year={2024},
}

@article{greff2021kubric,
    title = {Kubric: a scalable dataset generator}, 
    author = {Klaus Greff and Francois Belletti and Lucas Beyer and Carl Doersch and
              Yilun Du and Daniel Duckworth and David J Fleet and Dan Gnanapragasam and
              Florian Golemo and Charles Herrmann and Thomas Kipf and Abhijit Kundu and
              Dmitry Lagun and Issam Laradji and Hsueh-Ti (Derek) Liu and Henning Meyer and
              Yishu Miao and Derek Nowrouzezahrai and Cengiz Oztireli and Etienne Pot and
              Noha Radwan and Daniel Rebain and Sara Sabour and Mehdi S. M. Sajjadi and Matan Sela and
              Vincent Sitzmann and Austin Stone and Deqing Sun and Suhani Vora and Ziyu Wang and
              Tianhao Wu and Kwang Moo Yi and Fangcheng Zhong and Andrea Tagliasacchi},
    booktitle = {Proceedings of the IEEE Conference on Computer Vision and Pattern Recognition (CVPR)},
    year = {2022},
}

@InProceedings{Pan_2023_ICCV,
    author    = {Pan, Xiaqing and Charron, Nicholas and Yang, Yongqian and Peters, Scott and Whelan, Thomas and Kong, Chen and Parkhi, Omkar and Newcombe, Richard and Ren, Yuheng (Carl)},
    title     = {Aria Digital Twin: A New Benchmark Dataset for Egocentric 3D Machine Perception},
    booktitle = {ICCV},
    month     = {October},
    year      = {2023},
    pages     = {20133-20143}
}

@inproceedings{joo_iccv_2015,
    author = {Hanbyul Joo and Hao Liu and Lei Tan and Lin Gui and Bart Nabbe and Iain Matthews and Takeo Kanade and Shohei Nobuhara and Yaser Sheikh},
    title = {Panoptic Studio: A Massively Multiview System for Social Motion Capture},
    booktitle = {ICCV},
    year = {2015}
}

@inproceedings{balasingam2024drivetrack,
 author = {Arjun Balasingam and Joseph Chandler and Chenning Li and Zhoutong Zhang and Hari Balakrishnan},
 title = {DriveTrack: A Benchmark for Long-Range Point Tracking in Real-World Videos},
 booktitle = {CVPR},
 year = {2024}
}

@article{karaev2023dynamicstereo,
  title={DynamicStereo: Consistent Dynamic Depth from Stereo Videos},
  author={Nikita Karaev and Ignacio Rocco and Benjamin Graham and Natalia Neverova and Andrea Vedaldi and Christian Rupprecht},
  journal={CVPR},
  year={2023}
}

@inproceedings{ngo2025delta,
  title={Delta: Dense efficient long-range 3d tracking for any video},
  author={Ngo, Tuan and Zhuang, Peiye and Kalogerakis, Evangelos and Gan, Chuang and Tulyakov, Sergey and Lee, Hsin-Ying and Wang, Chaoyang},
  booktitle={International Conference on Learning Representations},
  volume={2025},
  pages={44620--44641},
  year={2025}
}

@article{ngo2025deltav2,
  title={DELTAv2: Accelerating dense 3D tracking},
  author={Ngo, Tuan Duc and Mirzaei, Ashkan and Qian, Guocheng and Liang, Hanwen and Gan, Chuang and Kalogerakis, Evangelos and Wonka, Peter and Wang, Chaoyang},
  journal={arXiv preprint arXiv:2508.01170},
  year={2025}
}

@inproceedings{cheng2026mose3,
  title     = {{MoSE3}: Learning World-Space {SE(3)} at Every Pixel},
  author    = {Cheng, Jiahuan and Li, Zhiyi and Xia, Tian and
               Cai, Ruojin and Du, Yilun and Wang, Qianqian},
  booktitle = {Advances in Neural Information Processing Systems (NeurIPS)},
  year      = {2026}
}

@article{zhang2026tapip3d,
  title={Tapip3d: Tracking any point in persistent 3d geometry},
  author={Zhang, Bowei and Ke, Lei and Harley, Adam and Fragkiadaki, Katerina},
  journal={Advances in Neural Information Processing Systems},
  volume={38},
  pages={135284--135303},
  year={2025}
}

@article{jain2026trackeverything,
  title={TrackEverything: Long Horizon Dense Tracking via De-Duplicating 3D Scene Representations},
  author={Jain, Ayush and Paruchuri, Sreeharsha and Gupta, Ishita and Zhang, Fan and Schmidt, Tanner and Engel, Jakob and Fragkiadaki, Katerina and Harley, Adam W},
  journal={arXiv preprint arXiv:2609.30222},
  year={2026}
}

@inproceedings{lu2026track4world,
  title={Track4world: Feedforward world-centric dense 3d tracking of all pixels},
  author={Lu, Jiahao and Xu, Jiayi and Hu, Wenbo and Zhu, Ruijie and Zhao, Chengfeng and Yeung, Sai-Kit and Shan, Ying and Liu, Yuan},
  booktitle={European Conference on Computer Vision},
  pages={184--204},
  year={2026},
  organization={Springer}
}

@article{nam2026trackcraft3r,
  title={TrackCraft3R: Repurposing Video Diffusion Transformers for Dense 3D Tracking},
  author={Nam, Jisu and Koo, Jahyeok and Son, Soowon and Jung, Jaewoo and An, Honggyu and Hur, Junhwa and Kim, Seungryong},
  journal={arXiv preprint arXiv:2605.12587},
  year={2026}
}

@inproceedings{harley2022particle,
  author    = {Adam W. Harley and Zhaoyuan Fang and Katerina Fragkiadaki}, 
  title     = {Particle Video Revisited: {T}racking Through Occlusions Using Point Trajectories},
  booktitle = {ECCV},
  year      = {2022}
}

@inproceedings{zhang2026d4rt,
  title={Efficiently Reconstructing Dynamic Scenes One D4RT at a Time},
  author={Zhang, Chuhan and Le Moing, Guillaume and Koppula, Skanda and Rocco, Ignacio and Momeni, Liliane and Xie, Junyu and Sun, Shuyang and Sukthankar, Rahul and Barral, Jo{\"e}lle K. and Hadsell, Raia and Ghahramani, Zoubin and Zisserman, Andrew and Zhang, Junlin and Sajjadi, Mehdi S. M.},
  booktitle={CVPR},
  year={2026}
}

@inproceedings{doersch2023tapir,
  title={Tapir: Tracking any point with per-frame initialization and temporal refinement},
  author={Doersch, Carl and Yang, Yi and Vecerik, Mel and Gokay, Dilara and Gupta, Ankush and Aytar, Yusuf and Carreira, Joao and Zisserman, Andrew},
  booktitle={ICCV},
  pages={10027--10038},
  year={2023},
  organization={IEEE}
}

@InProceedings{karaev2024cotracker3,
    author    = {Nikita Karaev and Iurii Makarov and Jianyuan Wang and Natalia Neverova and Andrea Vedaldi and Christian Rupprecht},
    title     = {{CoTracker3}: Simpler and Better Point Tracking by Pseudo-Labelling Real Videos},
    journal   = {arxiv},
    year      = {2024}
  }

@inproceedings{SpatialTracker,
    title={SpatialTracker: Tracking Any 2D Pixels in 3D Space},
    author={Xiao, Yuxi and Wang, Qianqian and Zhang, Shangzhan and Xue, Nan and Peng, Sida and Shen, Yujun and Zhou, Xiaowei},
    booktitle={Proceedings of the IEEE/CVF Conference on Computer Vision and Pattern Recognition (CVPR)},
    year={2024}
}

@inproceedings{xiao2025spatialtracker,
  title={SpatialTrackerV2: 3D Point Tracking Made Easy},
  author={Xiao, Yuxi and Wang, Jianyuan and Xue, Nan and Karaev, Nikita and Makarov, Iurii and Kang, Bingyi and Zhu, Xin and Bao, Hujun and Shen, Yujun and Zhou, Xiaowei},
  booktitle={ICCV},
  year={2025}
}

@INPROCEEDINGS{seurat,
  author={Cho, Seokju and Huang, Jiahui and Kim, Seungryong and Lee, Joon-Young},
  booktitle={CVPR}, 
  title={Seurat: From Moving Points to Depth}, 
  year={2025},
  volume={},
  number={},
  pages={7211-7221},
  doi={10.1109/CVPR52734.2025.00676}}

@inproceedings{som2024,
  title     = {Shape of Motion: 4D Reconstruction from a Single Video},
  author    = {Wang, Qianqian and Ye, Vickie and Gao, Hang and Zeng, Weijia and Austin, Jake and Li, Zhengqi and Kanazawa, Angjoo},
  booktitle   = {International Conference on Computer Vision (ICCV)},
  year      = {2025}
}

@misc{kong2026moge3,
author = {Kong, Li and Li, Ruicheng and Wang, Ruicheng and Xu, Sicheng and Yao, Chengtang and Xiang, Jianfeng and Yang, Jiaolong},
title = {MoGe-3: Fine-Detail Monocular Geometry Estimation with Self-Guided Sparse Volumetric Refinement},
howpublished = {arXiv},
year = {2026},
month = {July},
url = {https://www.microsoft.com/en-us/research/publication/moge-3-fine-detail-monocular-geometry-estimation-with-self-guided-sparse-volumetric-refinement/},
}

@InProceedings{Chen_2025_batrack,
    title     = {Back on Track: Bundle Adjustment for Dynamic Scene Reconstruction},
    author    = {Chen, Weirong and Zhang, Ganlin and Wimbauer, Felix and Wang, Rui and Araslanov, Nikita and Vedaldi, Andrea and Cremers, Daniel},
    booktitle = {ICCV},
    month     = {October},
    year      = {2025},
    pages     = {4951-4960}
}

@article{jeon2026point4d,
  title={Point4D: Long-range 4D Motion Reconstruction},
  author={Jeon, Minsik and Karhade, Jay and Ramanan, Deva and Tulsiani, Shubham},
  journal={arXiv preprint arXiv:2609.09145},
  year={2026}
}

@article{karhade2025any4d,
  title={Any4D: Unified feed-forward metric 4d reconstruction},
  author={Karhade, Jay and Keetha, Nikhil and Zhang, Yuchen and Gupta, Tanisha and Sharma, Akash and Scherer, Sebastian and Ramanan, Deva},
  journal={arXiv preprint arXiv:2512.10935},
  year={2025}
}

@inproceedings{luo20264rc,
   title     = {4RC: 4D Reconstruction via Conditional Querying Anytime and Anywhere},
   author    = {Yihang Luo and Shangchen Zhou and Yushi Lan and Xingang Pan and Chen Change Loy},
   booktitle = {ICML},
   year      = {2026}
}

@inproceedings{jiang2026omnix,
  title     = {OmniX: Any-view and Any-time 4D Reconstruction via Feed-forward Trajectory Fields},
  author    = {Jiang, Yanqin and Wang, Tengfei and Wang, Zhengwei and Cao, Chenjie and Wu, Junta and Luo, Wenhan and Hu, Weiming and Gao, Jin and Guo, Chunchao},
  booktitle = {ECCV},
  year      = {2026}
}

@article{huang2024training,
  title={Training an open-vocabulary monocular 3d detection model without 3d data},
  author={Huang, Rui and Zheng, Henry and Wang, Yan and Xia, Zhuofan and Pavone, Marco and Huang, Gao},
  journal={Advances in Neural Information Processing Systems},
  volume={37},
  pages={72145--72169},
  year={2024}
}

@inproceedings{lee2026plot,
  title={PLOT: Pseudo-Labeling via Object Tracking for Monocular 3D Object Detection},
  author={Lee, Seokyeong and Aung, Sithu and Choi, Junyong and Kim, Seungryong and Kim, Ig-Jae and Cho, Junghyun},
  booktitle={European Conference on Computer Vision},
  pages={593--611},
  year={2026},
  organization={Springer}
}

@article{depthanything3,
  title={Depth Anything 3: recovering the visual space from any views},
  author={Haotong Lin and Sili Chen and Jun Hao Liew and Donny Y. Chen and Zhenyu Li and Guang Shi and Jiashi Feng and Bingyi Kang},
  journal={arXiv preprint arXiv:2511.10647},
  year={2025}
}

@INPROCEEDINGS{barron2016fbs,
  author={Barron, Jonathan T. and Adams, Andrew and Shih, YiChang and Hernández, Carlos},
  booktitle={2015 IEEE Conference on Computer Vision and Pattern Recognition (CVPR)}, 
  title={Fast bilateral-space stereo for synthetic defocus}, 
  year={2015},
  volume={},
  number={},
  pages={4466-4474},
  doi={10.1109/CVPR.2015.7299076}
}

@inproceedings{luo2020cvd,
  author    = {Luo, Xuan and Huang, Jia{-}Bin and Szeliski, Richard and Matzen, Kevin and Kopf, Johannes},
  title     = {Consistent Video Depth Estimation},
  booktitle = {ACM Transactions on Graphics (Proceedings of ACM SIGGRAPH)},
  publisher = {ACM},
  volume = {39},
  number = {4},
  year = {2020}
}

@inproceedings{kopf2021rcvd,
 title={Robust Consistent Video Depth Estimation},
 author={Kopf, Johannes and Rong, Xuejian and Huang, Jia-Bin},
 year={2021},
 booktitle={IEEE/CVF Conference on Computer Vision and Pattern Recognition},
}

@inproceedings{wang2023omnimotion,
  title     = {Tracking Everything Everywhere All at Once},
  author    = {Wang, Qianqian and Chang, Yen-Yu and Cai, Ruojin and Li, Zhengqi and Hariharan, Bharath and Holynski, Aleksander and Snavely, Noah},
  booktitle = {International Conference on Computer Vision},
  year      = {2023}
}

@article{lei2024mosca,
  title={MoSca: Dynamic Gaussian Fusion from Casual Videos via 4D Motion Scaffolds},
  author={Lei, Jiahui and Weng, Yijia and Harley, Adam and Guibas, Leonidas and Daniilidis, Kostas},
  journal={arXiv preprint arXiv:2405.17421},
  year={2024}
}

@inproceedings{Zhang2022StructureAM,
  title     = {Structure and Motion from Casual Videos},
  author    = {Zhoutong Zhang and Forrester Cole and Zhengqi Li and Michael Rubinstein and Noah Snavely and William T. Freeman},
  booktitle = {European Conference on Computer Vision (ECCV)},
  year      = {2022},
  pages     = {20--37}
}

@inproceedings{rockwell2025dynpose,
  title={Dynamic Camera Poses and Where to Find Them},
  author={Rockwell, Chris and Tung, Joseph and Lin, Tsung-Yi and Liu, Ming-Yu and Fouhey, David F. and Lin, Chen-Hsuan},
  booktitle={IEEE/CVF Conference on Computer Vision and Pattern Recognition (CVPR)},
  year={2025}
}

@article{cho2024local,
  title={Local All-Pair Correspondence for Point Tracking},
  author={Cho, Seokju and Huang, Jiahui and Nam, Jisu and An, Honggyu and Kim, Seungryong and Lee, Joon-Young},
  journal={arXiv preprint arXiv:2407.15420},
  year={2024}
}

@article{banerjee2025hot3d,
  title={{HOT3D}: Hand and Object Tracking in {3D} from Egocentric Multi-View Videos},
  author={Banerjee, Prithviraj and Shkodrani, Sindi and Moulon, Pierre and Hampali, Shreyas and Han, Shangchen and Zhang, Fan and Zhang, Linguang and Fountain, Jade and Miller, Edward and Basol, Selen and Newcombe, Richard and Wang, Robert and Engel, Jakob Julian and Hodan, Tomas},
  journal={CVPR},
  year={2025}
}

@article{fischler1981random,
  title={Random sample consensus: a paradigm for model fitting with applications to image analysis and automated cartography},
  author={Fischler, Martin A and Bolles, Robert C},
  journal={Communications of the ACM},
  volume={24},
  number={6},
  pages={381--395},
  year={1981},
  publisher={ACM, New York, NY, USA}
}

@misc{carion2025sam3segmentconcepts,
      title={SAM 3: Segment Anything with Concepts},
      author={Nicolas Carion and Laura Gustafson and Yuan-Ting Hu and Shoubhik Debnath and Ronghang Hu and Didac Suris and Chaitanya Ryali and Kalyan Vasudev Alwala and Haitham Khedr and Andrew Huang and Jie Lei and Tengyu Ma and Baishan Guo and Arpit Kalla and Markus Marks and Joseph Greer and Meng Wang and Peize Sun and Roman Rädle and Triantafyllos Afouras and Effrosyni Mavroudi and Katherine Xu and Tsung-Han Wu and Yu Zhou and Liliane Momeni and Rishi Hazra and Shuangrui Ding and Sagar Vaze and Francois Porcher and Feng Li and Siyuan Li and Aishwarya Kamath and Ho Kei Cheng and Piotr Dollár and Nikhila Ravi and Kate Saenko and Pengchuan Zhang and Christoph Feichtenhofer},
      year={2025},
      eprint={2511.16719},
      archivePrefix={arXiv},
      primaryClass={cs.CV},
      url={https://arxiv.org/abs/2511.16719},
}

@inproceedings{3001460.3001507,
author = {Ester, Martin and Kriegel, Hans-Peter and Sander, J{\"o}rg and Xu, Xiaowei},
title = {A density-based algorithm for discovering clusters in large spatial databases with noise},
year = {1996},
publisher = {AAAI Press},
booktitle = {Proceedings of the Second International Conference on Knowledge Discovery and Data Mining},
pages = {226–231},
numpages = {6},
location = {Portland, Oregon},
series = {KDD'96}
}

@inproceedings{li2024decomposition,
  title={Decomposition betters tracking everything everywhere},
  author={Li, Rui and Liu, Dong},
  booktitle={European Conference on Computer Vision},
  pages={220--235},
  year={2024},
  organization={Springer}
}

@inproceedings{dust3r_cvpr24,
      title={DUSt3R: Geometric 3D Vision Made Easy}, 
      author={Shuzhe Wang and Vincent Leroy and Yohann Cabon and Boris Chidlovskii and Jerome Revaud},
      booktitle = {CVPR},
      year = {2024}
}

@inproceedings{glob3r2026,
  title={Glob3R: Global Structure-from-Motion with 3D Foundation Models},
  author={Deng, Junyuan and Li, Heng and Qiu, Kejie and Qiu, Lingteng and Peng, Rui and Shen, Weichao and Yuan, Weihao and Zhu, Siyu and Dong, Zilong and Tan, Ping},
  booktitle={Advances in Neural Information Processing Systems},
  year={2026}
}

@inproceedings{li2025megasam,
  title     = {{MegaSaM}: Accurate, Fast and Robust Structure and Motion from Casual Dynamic Videos},
  author    = {Li, Zhengqi and Tucker, Richard and Cole, Forrester and Wang, Qianqian and Jin, Linyi and Ye, Vickie and Kanazawa, Angjoo and Holynski, Aleksander and Snavely, Noah},
  booktitle = {Proceedings of the IEEE/CVF Conference on Computer Vision and Pattern Recognition},
  year      = {2025}}

@article{achiam2023gpt,
  title={Gpt-4 technical report},
  author={Achiam, Josh and Adler, Steven and Agarwal, Sandhini and Ahmad, Lama and Akkaya, Ilge and Aleman, Florencia Leoni and Almeida, Diogo and Altenschmidt, Janko and Altman, Sam and Anadkat, Shyamal and others},
  journal={arXiv preprint arXiv:2303.08774},
  year={2023}
}

@inproceedings{st4rtrack2025,
  title={St4RTrack: Simultaneous 4D Reconstruction and Tracking in the World},
  author={Feng*, Haiwen and Zhang*, Junyi and Wang, Qianqian and Ye, Yufei and Yu, Pengcheng and Black, Michael J. and Darrell, Trevor and Kanazawa, Angjoo},
  booktitle={Proceedings of the IEEE/CVF International Conference on Computer Vision},
  year={2025}
}

@misc{piccinelli2025unidepthv2,
      title={{U}ni{D}epth{V2}: Universal Monocular Metric Depth Estimation Made Simpler}, 
      author={Luigi Piccinelli and Christos Sakaridis and Yung-Hsu Yang and Mattia Segu and Siyuan Li and Wim Abbeloos and Luc Van Gool},
      year={2025},
      eprint={2502.20110},
      archivePrefix={arXiv},
      primaryClass={cs.CV},
      url={https://arxiv.org/abs/2502.20110}, 
}

@misc{zhang2026molmomotion,
      title={MolmoMotion: Forecasting Point Trajectories in 3D with Language Instruction},
      author={Jianing Zhang and Chenhao Zheng and Yajun Yang and Max Argus and Rustin Soraki and Winson Han and Taira Anderson and Chun-Liang Li and Shuo Liu and Jiafei Duan and Zhongzheng Ren and Jieyu Zhang and Ranjay Krishna},
      year={2026},
      eprint={2606.18558},
      archivePrefix={arXiv},
      primaryClass={cs.CV},
      url={https://arxiv.org/abs/2606.18558},
}
}

\clearpage
\setcounter{page}{1}
\maketitlesupplementary

\definecolor{cvprblue}{rgb}{0.21,0.49,0.74}
\newcommand{\figph}[3]{\fbox{\parbox[c][#2][c]{\dimexpr#1-2\fboxsep-2\fboxrule\relax}{\centering\footnotesize\color{gray}#3}}}
\newcommand{\pxs}{\,px@256}
\renewcommand{\thesection}{\Alph{section}}

\appendix


\section*{Supplementary Overview}
This document provides evaluation protocols, implementation details, additional quantitative results, ablations and analyses, runtime analysis, qualitative examples, and limitations supporting the main paper.

We also include a self-contained HTML project page in the supplementary materials, requiring no external links or resources.
It features extensive video comparisons, interactive 3D visualizations, and visual explanations of our method.
We strongly encourage readers to explore this page for a more comprehensive understanding of our approach and its improvements over existing trackers.
For readers who prefer not to use the interactive viewer, we also provide supplementary videos with additional visual comparisons.

\vspace{5pt}
\noindent\textbf{Contents}\\
\vspace{-5pt}

\hyperref[sec:supp_protocol]{\ref{sec:supp_protocol}. Experimental details} (p.~\pageref{sec:supp_protocol})

\hyperref[sec:supp_implementation]{\ref{sec:supp_implementation}. Implementation details} (p.~\pageref{sec:supp_implementation})

\hyperref[sec:supp_quantitative]{\ref{sec:supp_quantitative}. Additional quantitative results} (p.~\pageref{sec:supp_quantitative})

\hyperref[sec:supp_ablation]{\ref{sec:supp_ablation}. Additional ablations and analyses} (p.~\pageref{sec:supp_ablation})

\hyperref[sec:supp_runtime]{\ref{sec:supp_runtime}. Runtime analysis} 
(p.~\pageref{sec:supp_runtime})

\hyperref[sec:supp_qualitative]{\ref{sec:supp_qualitative}. Additional qualitative results} (p.~\pageref{sec:supp_qualitative})

\hyperref[sec:supp_limitations]{\ref{sec:supp_limitations}. Limitations and failure cases} (p.~\pageref{sec:supp_limitations})

\section{Experimental details}
\label{sec:supp_protocol}
\subsection{Datasets}

\paragraph{TAP-Vid-3D}
We evaluate on the \texttt{minival} split of TAP-Vid-3D~\cite{koppula2024tapvid3d} (DriveTrack~\cite{balasingam2024drivetrack}, ADT~\cite{Pan_2023_ICCV} and Panoptic Studio~\cite{Pan_2023_ICCV}).
Teacher depth estimation failed for two of the 150 clips, one from DriveTrack and one from ADT, due to processing errors. We exclude these clips for all methods and evaluate on the remaining 148 clips (49 / 49 / 50).
We report the official AJ, $\text{APD}_{3D}$ and OA ($\times 100$) in camera coordinates with per-clip median depth scaling, on full-length videos with all queries; every method is lifted or run with the ground-truth intrinsics.
Averages are means over the three subsets.
All numbers come from our own runs under this protocol.

\paragrapht{HOT3D.}
HOT3D~\cite{banerjee2025hot3d} records hand--object interaction with a head-mounted Aria camera and provides motion-capture 6-DoF poses and meshes of its 33 objects, but no point tracks.
We turn it into a 3D tracking benchmark as follows, similar to MolmoMotion~\cite{zhang2026molmomotion}.
We take 50 clips of 150 frames from the Aria recordings of the HOT3D-Clips training split, the only split with public ground truth, spread over the recording sequences.
As TAP-Vid-3D does for ADT, we rectify the fisheye images, here to a $512\times512$ pinhole camera.
Per clip, we sample 512 points on the surfaces of the object meshes and move them with the object poses to obtain 3D tracks in camera coordinates. A point is visible when it lies inside the object's modal mask and passes a z-buffer test against all objects. Each track is visible in at least four frames and gets its query at a random visible frame. The ground truth covers the objects only, moving and resting ones; an object counts as dynamic when it moves more than 2\,cm.

\subsection{Baselines and initializations}
\paragraph{Released settings.}
DELTAv2~\cite{ngo2025deltav2} uses UniDepthV2~\cite{piccinelli2025unidepthv2} depth.
TAPIP3D~\cite{zhang2026tapip3d} and TrackEverything~\cite{jain2026trackeverything} use MegaSaM~\cite{li2025megasam} depth and camera poses, as in their TAP-Vid-3D evaluations.
For TrackEverything~\cite{jain2026trackeverything}, we use its bidirectional option for the frames before each query.
CoTracker3~\cite{karaev2024cotracker3} tracks in 2D and is lifted with MegaSaM~\cite{li2025megasam} depth.
Methods that predict their own depth are lifted at that depth with the ground-truth intrinsics.

\paragrapht{4D reconstruction methods.}
Any4D~\cite{karhade2025any4d}, 4RC~\cite{luo20264rc}, OmniX~\cite{jiang2026omnix}, Point4D~\cite{jeon2026point4d}, and MoSE3~\cite{cheng2026mose3} predict trajectories for pixels in input frames rather than arbitrary query points.
To adapt them to query-based evaluation, we track pixels from the first, middle, and last frames and assign each query its nearest trajectory at the query frame.
For methods without visibility predictions, we determine visibility using image boundaries and predicted depth maps.
These methods generally perform poorly under this protocol, partly due to inaccurate query initialization and depth-scale drift across temporal windows.

\paragrapht{Long-video evaluation.}
We process 4RC and OmniX on full videos, while Any4D and Point4D require windowed inference with depth-scale alignment.
For Point4D, we additionally process reversed videos to support backward tracking.
TrackCraft3R~\cite{nam2026trackcraft3r}, which operates on short clips and tracks first-frame pixels, is evaluated by chaining overlapping forward and backward predictions using our teacher depth and camera poses.
Its results therefore reflect the adapted long-video protocol rather than its native setting.

\paragrapht{Initializations of our refinement.}
For DELTAv2, TAPIP3D, and TrackEverything, rows labeled \emph{+ our depth} or \emph{+ our depth \& poses} indicate that the trackers are run with our teacher depth and, where applicable, camera poses.
These predictions serve as input to our refinement.
For methods that estimate their own depth, we refine their original predictions while retaining their depth estimates as candidates for depth fusion.

\subsection{Sparse tracking with support tracks}
The benchmarks query a few hundred sparse points per clip, and these give too little evidence for fitting a rigid group.
We therefore add \emph{support tracks}: a stride-8 grid on the first frame, tracked by DELTAv2 on our teacher depth.
We use the same support tracks, whatever tracker we refine.
Support tracks enter only the grouping and the fits.
Outputs and metrics use the query tracks only, so every method is scored on the same points.
Queries and support tracks together number 3{,}484 per clip (median).
The redundancy analysis in the main paper (Fig.~\suppref{8}) varies the number of support tracks.

\subsection{Additional ablation settings}
\label{sec:supp_abl_setup2}

\paragrapht{Per-track vs. group-wise fitting.}
For \cref{tab:pertrack}, all methods use identical DELTAv2 predictions, depth candidates, and camera poses, preserving the original 2D correspondences while refining depth.
Robust depth fusion directly uses the per-frame fused depth, while the log-depth curve baseline independently fits a cubic B-spline to each track's depth candidates with a Cauchy-robust loss.
The 3D B-spline baseline applies our tubelet fitting procedure to each trajectory independently, using the same spline knots, geometric residuals, robust optimization, and static/dynamic model selection.
In contrast, our group-wise tubelets jointly fit trajectories belonging to the same object.
We evaluate all methods both before and after static world anchoring.
For a fair comparison, the static tracks are identified once from the initial group-wise tubelet fitting and shared across all methods.
After anchoring, each method is refitted using the same corrected depth candidates and camera poses.

\paragrapht{Additional training vs. refinement.}
For \cref{tab:learn_refine}, we fine-tune DELTAv2 for 3{,}500 optimizer steps using AdamW and a one-cycle learning rate schedule (peak $5\times10^{-5}$).
Training uses 256 tracks per 24-frame sample, with Kubric~\cite{greff2021kubric} and 500 in-the-wild DynPose-100K~\cite{rockwell2025dynpose} clips mixed equally.
The in-the-wild clips are selected using a ground-truth-free score favoring camera parallax, rigid objects, occlusions, and visible background.
For each clip, we sample 4{,}000 first-frame queries and obtain pseudo-labels from TAPIP3D using our teacher depth and camera poses.
We compare these raw predictions with their TrackOpt-refined counterparts, preserving the original visibility labels and aligning both to the teacher-depth scale.
All models use teacher depth during training and evaluation, except the refined-depth setting ($^\ddagger$), which uses our refined depth in both.
For the depth augmentation ablation, we train on Kubric only: A0 uses the default DELTA augmentation, A1 applies frame-independent depth perturbations, and A2 introduces temporally correlated drift with matched noise variance.
In A1, the perturbations combine global scale, spatially varying ($4\times4$ grid), and pixel-level noise; in A2, the global and spatial components follow an Ornstein--Uhlenbeck process.
We apply the same refinement procedure to each fine-tuned model using unchanged support tracks and hyperparameters.
The reported 95\% confidence intervals are computed by 2{,}000 clip-level bootstrap resamples within each subset.


\begin{table}[hbt]
\centering
\footnotesize
\tabcolsep=0.1em
\caption{\textbf{Hyperparameters}, shared by all datasets and trackers. px@256: pixels at a 256-pixel short image side.}
\vspace{-10pt}
\begin{tabular*}{\linewidth}{@{\extracolsep{\fill}}l l r}
\toprule
\textbf{Step} & \textbf{Parameter} & \textbf{Value} \\
\midrule
Depth fusion & redundancy scale $\tau_r$ (log depth) & 0.005 \\
             & Cauchy scale $\sigma_f$ (log depth) & 0.03 \\
             & IRLS iterations & 5 \\
\midrule
Tubelet fitting & B-spline knot spacing & 0.25\,s \\
                & RANSAC hypotheses & 200 \\
                & inlier scale, 2D & 4\pxs{} \\
                & inlier scale, log depth & 0.05 \\
                & static / rigid support ratio & $\ge 0.98$ \\
\midrule
Static anchoring & static-track inlier fraction & 0.5 \\
                 & iterations & 6 \\
\midrule
Depth motion & search range of $\log\lambda_t$ & $\pm 0.3$ \\
             & Cauchy scale & 2\pxs{} \\
\bottomrule
\end{tabular*}
\vspace{-10pt}
\label{tab:supp_hyper}
\end{table}

\section{Implementation details}
\label{sec:supp_implementation}

Our refinement requires no training or learned parameters.
It runs on a single CPU core using NumPy and SciPy, with L-BFGS optimization implemented in PyTorch (float64).
We use the same hyperparameters across all datasets and trackers, as listed in \cref{tab:supp_hyper}.
Image-space errors are measured in px@256, corresponding to pixels at a 256-pixel short-side resolution.

\subsection{Inputs and depth fusion}

\paragrapht{Auxiliary inputs.}
We use UniDepthV2~\cite{piccinelli2025unidepthv2}, MoGe-3~\cite{kong2026moge3}, our teacher depth, and the tracker's own depth as depth candidates.
UniDepthV2 and MoGe-3 use ground-truth intrinsics and field of view, respectively.
Our teacher depth combines Depth Anything~3~\cite{depthanything3} and MoGe-3 in log space with equal weights, using the metric scale of MoGe-3.
Camera poses are estimated by Depth Anything~3 and rescaled accordingly.
We obtain video-consistent instance masks using SAM~3~\cite{carion2025sam3segmentconcepts}, prompted with object lists generated by ChatGPT~\cite{achiam2023gpt}.
Our method does not rely on predefined object classes and can use any video-consistent instance segmentation method.
Depth maps are sampled at visible observations, while occluded observations use only the tracker's depth.

\paragrapht{Depth fusion.}
We align depth candidates to MoGe-3 using a clip-wise median log-depth ratio and downweight near-duplicate candidates to avoid redundant contributions ($\tau_r$).
For each observation, we fuse log-depth estimates using a weighted median followed by five Cauchy IRLS iterations ($\sigma_f$).
The fused depth initializes grouping and tubelet fitting, while subsequent optimization retains all depth candidates.

\ifdefined\cellcolor\else\errmessage{table needs \string\usepackage{colortbl} in the preamble}\fi
\definecolor{tfobestbg}{rgb}{0.934,0.830,0.842}
\definecolor{tfosecondbg}{rgb}{0.970,0.938,0.943}
\definecolor{tfoup}{rgb}{0.267,0.418,0.368}
\definecolor{tfodown}{rgb}{0.659,0.359,0.279}
\definecolor{tfozero}{rgb}{0.541,0.537,0.518}
\providecommand{\tfobest}[1]{\cellcolor{tfobestbg}{#1}}
\providecommand{\tfosecond}[1]{\cellcolor{tfosecondbg}{#1}}
\providecommand{\tfoshowgain}{1}
\providecommand{\tfogainup}[1]{\ifnum\tfoshowgain=1\,{\tiny\color{tfoup}#1}\fi}
\providecommand{\tfogaindown}[1]{\ifnum\tfoshowgain=1\,{\tiny\color{tfodown}#1}\fi}
\providecommand{\tfogainzero}[1]{\ifnum\tfoshowgain=1\,{\tiny\color{tfozero}#1}\fi}
\providecommand{\tfomissing}{-}
\begin{table*}[t]
\centering
\small
\tabcolsep=0.1em
\caption{
    \textbf{Additional baseline comparisons on TAP-Vid-3D \texttt{minival}.}
    Official metrics ($\times 100$) with median depth scaling and ground-truth intrinsics, following the main paper.
    We refine the original predictions of each method, retaining their depth estimates as candidates for depth fusion.
    For TrackEverything, we additionally report results using our teacher depth and camera poses, separating initialization gains from refinement.
    All methods use DELTAv2~\cite{ngo2025deltav2} support tracks for refinement.
    Small numbers indicate changes from the preceding row.
    Visibility is preserved during refinement.
}\vspace{-10pt}
\begin{tabular*}{\linewidth}{@{\extracolsep{\fill}}l ccc ccc ccc ccc}
\toprule
\multirow{2}[2]{*}{\textbf{Method}} & \multicolumn{3}{c}{\textbf{DriveTrack}} & \multicolumn{3}{c}{\textbf{ADT}} & \multicolumn{3}{c}{\textbf{PStudio}} & \multicolumn{3}{c}{\textbf{Average}} \\
\cmidrule(lr){2-4}\cmidrule(lr){5-7}\cmidrule(lr){8-10}\cmidrule(lr){11-13}
 & AJ~$\uparrow$ & $\text{APD}_{3D}$~$\uparrow$ & OA~$\uparrow$ & AJ~$\uparrow$ & $\text{APD}_{3D}$~$\uparrow$ & OA~$\uparrow$ & AJ~$\uparrow$ & $\text{APD}_{3D}$~$\uparrow$ & OA~$\uparrow$ & AJ~$\uparrow$ & $\text{APD}_{3D}$~$\uparrow$ & OA~$\uparrow$ \\
\midrule
TrackEverything~\cite{jain2026trackeverything}
  & 15.1 & 21.8 & 83.1 & 24.0 & 33.4 & 90.3 & 16.9 & 26.4 & 86.0 & 18.7 & 27.2 & 86.5 \\
\quad + our depth \& poses
  & 16.2\tfogainup{+1.1} & 23.6\tfogainup{+1.8} & 86.1 & 31.2\tfogainup{+7.2} & 41.6\tfogainup{+8.2} & 90.6 & 20.9\tfogainup{+4.0} & 31.2\tfogainup{+4.8} & 86.2 & 22.8\tfogainup{+4.1} & 32.1\tfogainup{+4.9} & 87.6 \\
\quad\textbf{+ Ours}
  & 19.6\tfogainup{+3.4} & 27.8\tfogainup{+4.2} & 86.1 & 31.5\tfogainup{+0.3} & 41.9\tfogainup{+0.3} & 90.6 & 21.7\tfogainup{+0.8} & 32.0\tfogainup{+0.8} & 86.2 & 24.2\tfogainup{+1.4} & 33.9\tfogainup{+1.8} & 87.6 \\
\midrule
\midrule
MoSE3~\cite{cheng2026mose3}
  & 9.5 & 15.0 & 80.2 & 19.6 & 27.7 & 88.7 & 21.4 & 31.9 & 85.6 & 16.8 & 24.9 & 84.9 \\
\quad\textbf{+ Ours}
  & 10.4\tfogainup{+0.9} & 16.0\tfogainup{+1.0} & 80.2 & 25.9\tfogainup{+6.3} & 35.3\tfogainup{+7.6} & 88.7 & 19.4\tfogaindown{$-$2.0} & 29.0\tfogaindown{$-$2.9} & 85.6 & 18.6\tfogainup{+1.8} & 26.8\tfogainup{+1.9} & 84.9 \\
\midrule
\midrule
Any4D~\cite{karhade2025any4d}
  & 8.0 & 12.6 & 78.8 & 11.6 & 17.3 & 81.7 & 6.1 & 11.3 & 76.5 & 8.5 & 13.7 & 79.0 \\
\quad\textbf{+ Ours}
  & 9.8\tfogainup{+1.8} & 15.4\tfogainup{+2.8} & 78.8 & 17.0\tfogainup{+5.4} & 23.6\tfogainup{+6.3} & 81.7 & 5.4\tfogaindown{$-$0.7} & 9.6\tfogaindown{$-$1.7} & 76.5 & 10.7\tfogainup{+2.2} & 16.2\tfogainup{+2.5} & 79.0 \\
\cmidrule{1-13}
Point4D~\cite{jeon2026point4d}
  & 2.7 & 5.2 & 76.8 & 4.8 & 9.3 & 69.2 & 5.6 & 10.4 & 78.7 & 4.4 & 8.3 & 74.9 \\
\quad\textbf{+ Ours}
  & 3.8\tfogainup{+1.1} & 7.0\tfogainup{+1.8} & 76.8 & 9.3\tfogainup{+4.5} & 15.9\tfogainup{+6.6} & 69.2 & 9.5\tfogainup{+3.9} & 16.3\tfogainup{+5.9} & 78.7 & 7.5\tfogainup{+3.1} & 13.1\tfogainup{+4.8} & 74.9 \\
\bottomrule
\end{tabular*}\vspace{-10pt}
\label{tab:supp_4d_tap}
\end{table*}

\subsection{Group-wise tubelet fitting}
\label{sec:supp_tube}

\paragrapht{Object grouping.}
We assign trajectories to video-consistent instances based on their most frequent mask assignments across sampled frames.
Ambiguous or unassigned trajectories are grouped using spatial and motion affinities, with nearest-neighbor voting and DBSCAN~\cite{3001460.3001507}.
We keep stationary background trajectories separate from moving-object groups.

\paragrapht{Tubelet fitting and refinement.}
For each group, we model shared rigid motion using B-spline-parameterized rotations and translations, while static groups maintain fixed world-space points.
We estimate these models through group-wise RANSAC, using 2D reprojection and depth consistency to evaluate hypotheses, followed by robust local optimization.
Static and rigid models are selected based on their geometric support, favoring the static model when both explain the observations comparably well.
The fitted models refine trajectory depths while preserving the original 2D correspondences and visibility.
Outlier observations and ungrouped trajectories are handled independently.

\ifdefined\cellcolor\else\errmessage{table needs \string\usepackage{colortbl} in the preamble}\fi
\definecolor{tfobestbg}{rgb}{0.934,0.830,0.842}
\definecolor{tfosecondbg}{rgb}{0.970,0.938,0.943}
\definecolor{tfoup}{rgb}{0.267,0.418,0.368}
\definecolor{tfodown}{rgb}{0.659,0.359,0.279}
\definecolor{tfozero}{rgb}{0.541,0.537,0.518}
\providecommand{\tfobest}[1]{\cellcolor{tfobestbg}{#1}}
\providecommand{\tfosecond}[1]{\cellcolor{tfosecondbg}{#1}}
\providecommand{\tfoshowgain}{1}
\providecommand{\tfogainup}[1]{\ifnum\tfoshowgain=1\,{\tiny\color{tfoup}#1}\fi}
\providecommand{\tfogaindown}[1]{\ifnum\tfoshowgain=1\,{\tiny\color{tfodown}#1}\fi}
\providecommand{\tfogainzero}[1]{\ifnum\tfoshowgain=1\,{\tiny\color{tfozero}#1}\fi}
\providecommand{\tfomissing}{-}
\begin{table}[t]
\centering
\footnotesize
\tabcolsep=0.3em
\caption{
    \textbf{Additional baseline comparisons on HOT3D}~\cite{banerjee2025hot3d}.
    Results on 50 held-out clips, using the same metrics and evaluation protocol as Tab.~\ref{tab:supp_4d_tap}.
    Refinement operates on each method's predicted tracks, retaining their depth estimates as candidates for depth fusion.
    For TrackEverything, we separately report results using our teacher depth and camera poses before refinement.
    Small numbers indicate changes from the preceding row.
    Visibility is preserved during refinement.
}\vspace{-10pt}
\begin{tabular*}{\linewidth}{@{\extracolsep{\fill}}l ccc}
\toprule
\textbf{Method} & AJ~$\uparrow$ & $\text{APD}_{3D}$~$\uparrow$ & OA~$\uparrow$ \\
\midrule
TrackEverything~\cite{jain2026trackeverything}
  & 21.2 & 35.8 & 78.4 \\
\quad + our depth, poses
  & 26.2\tfogainup{+5.0} & 43.5\tfogainup{+7.7} & 79.1 \\
\quad\textbf{+ Ours}
  & 27.4\tfogainup{+1.2} & 45.3\tfogainup{+1.8} & 79.1 \\
\midrule
\midrule
MoSE3~\cite{cheng2026mose3}
  & 22.6 & 38.9 & 76.6 \\
\quad\textbf{+ Ours}
  & 23.0\tfogainup{+0.4} & 39.4\tfogainup{+0.5} & 76.6 \\
\midrule
\midrule
Any4D~\cite{karhade2025any4d}
  & 10.6 & 20.4 & 71.2 \\
\quad\textbf{+ Ours}
  & 12.1\tfogainup{+1.5} & 22.0\tfogainup{+1.6} & 71.2 \\
\cmidrule{1-4}
Point4D~\cite{jeon2026point4d}
  & 4.1 & 9.6 & 61.4 \\
\quad\textbf{+ Ours}
  & 6.9\tfogainup{+2.8} & 15.3\tfogainup{+5.7} & 61.4 \\
\bottomrule
\end{tabular*}\vspace{-10pt}
\label{tab:supp_4d_hot3d}
\end{table}

\subsection{Static world anchoring}

We select static tracks that are inliers in at least half of their visible frames, using 8--4{,}000 tracks per clip.
Their repeated observations constrain per-source, frame-dependent log-depth corrections and a shared camera translation scale.
We alternately estimate these variables and the static world points for six iterations, using median-based updates and a one-dimensional scale search.
The median correction of MoGe-3 is fixed to zero to resolve the global scale ambiguity, and camera translation scale is optimized only when camera motion is present.
Depth corrections are applied only to static tracks, while the camera translation scale is shared across the scene.
We then repeat depth fusion and tubelet fitting using the same groups.

\subsection{Depth motion from 2D}

For moving rigid groups, we correct residual camera-axis motion using their 2D trajectories.
At each frame, we adjust the group depth along its centroid viewing ray by a factor $\lambda_t$, preserving relative 3D positions.
We estimate $\log\lambda_t$ through a grid search over $[-0.3,0.3]$, minimizing Cauchy-robust reprojection errors over visible inliers.
The corrections are temporally smoothed using the tubelet B-spline, weighted by inlier support, and normalized to have zero weighted mean.
This preserves the overall depth scale while correcting relative depth motion.

\ifdefined\cellcolor\else\errmessage{table needs \string\usepackage{colortbl} in the preamble}\fi
\definecolor{tfobestbg}{rgb}{0.934,0.830,0.842}
\definecolor{tfosecondbg}{rgb}{0.970,0.938,0.943}
\definecolor{tfoup}{rgb}{0.267,0.418,0.368}
\definecolor{tfodown}{rgb}{0.659,0.359,0.279}
\definecolor{tfozero}{rgb}{0.541,0.537,0.518}
\providecommand{\tfobest}[1]{\cellcolor{tfobestbg}{#1}}
\providecommand{\tfosecond}[1]{\cellcolor{tfosecondbg}{#1}}
\providecommand{\tfoshowgain}{1}
\providecommand{\tfogainup}[1]{\ifnum\tfoshowgain=1\,{\tiny\color{tfoup}#1}\fi}
\providecommand{\tfogaindown}[1]{\ifnum\tfoshowgain=1\,{\tiny\color{tfodown}#1}\fi}
\providecommand{\tfogainzero}[1]{\ifnum\tfoshowgain=1\,{\tiny\color{tfozero}#1}\fi}
\providecommand{\tfomissing}{-}

\definecolor{tfogreytext}{gray}{0.55}
\providecommand{\tfogrey}[1]{\textcolor{tfogreytext}{#1}}
\begin{table}[t]
\centering
\footnotesize
\tabcolsep=0.3em
\caption{
    \textbf{World-coordinate 3D point tracking on PointOdyssey~\cite{pointodyssey} and Dynamic Replica~\cite{karaev2023dynamicstereo}.}
    We report $\text{APD}_{3D}$ ($\times 100$) on the first 64 frames after global Sim(3) alignment, for all and dynamic points.
    Both datasets contain 50 test clips following~\cite{st4rtrack2025}.
    Grey rows indicate methods trained on these datasets and are excluded from ranking.
    DELTAv2 and TAPIP3D are evaluated with our teacher depth and camera poses before and after refinement.
    Small numbers indicate changes from the preceding row.
}
\vspace{-10pt}
\begin{tabular*}{\linewidth}{@{\extracolsep{\fill}}l cc cc}
\toprule
\multirow{2}[2]{*}{\textbf{Method}} & \multicolumn{2}{c}{\textbf{PointOdyssey}} & \multicolumn{2}{c}{\textbf{Dynamic Replica}} \\
\cmidrule(lr){2-3}\cmidrule(lr){4-5}
 & All & Dyn. & All & Dyn. \\
\midrule
\tfogrey{St4RTrack~\cite{st4rtrack2025}}
  & \tfogrey{70.7} & \tfogrey{75.9} & \tfogrey{76.3} & \tfogrey{79.0} \\
\tfogrey{Track4World~\cite{lu2026track4world}}
  & \tfogrey{67.5} & \tfogrey{69.2} & \tfogrey{79.1} & \tfogrey{73.0} \\
\tfogrey{SpatialTrackerV2~\cite{xiao2025spatialtracker}$^{*}$}
  & \tfogrey{73.7} & \tfogrey{64.5} & \tfogrey{72.2} & \tfogrey{70.2} \\
\tfogrey{MoSE3~\cite{cheng2026mose3}$^{*}$}
  & \tfogrey{76.0} & \tfogrey{72.8} & \tfogrey{84.2} & \tfogrey{81.9} \\
\tfogrey{TrackCraft3R~\cite{nam2026trackcraft3r}$^{\dagger}$}
  & \tfogrey{72.2} & \tfogrey{64.6} & \tfogrey{81.9} & \tfogrey{68.8} \\
\tfogrey{TrackEverything~\cite{jain2026trackeverything}}
  & \tfogrey{62.4} & \tfogrey{62.8} & \tfogrey{79.4} & \tfogrey{68.5} \\
\tfogrey{Any4D~\cite{karhade2025any4d}$^{*}$}
  & \tfogrey{71.1} & \tfogrey{61.4} & \tfogrey{81.6} & \tfogrey{67.8} \\
\tfogrey{Point4D~\cite{jeon2026point4d}$^{*}$}
  & \tfogrey{66.8} & \tfogrey{52.8} & \tfogrey{77.2} & \tfogrey{65.1} \\
\midrule
\begin{tabular}[c]{@{}l@{}}CoTracker3~\cite{karaev2024cotracker3}\\\quad + MegaSaM~\cite{li2025megasam}\end{tabular}
  & 45.6 & 48.2 & 75.5 & 65.3 \\
\midrule
DELTAv2~\cite{ngo2025deltav2}
  & \tfomissing & \tfomissing & \tfomissing & \tfomissing \\
\quad + our depth \& poses
  & 68.9 & \tfosecond{70.7} & 82.9 & 70.6 \\
\quad\textbf{+ Ours}
  & 74.1\tfogainup{+5.2} & \tfobest{72.3\tfogainup{+1.6}} & \tfobest{86.7\tfogainup{+3.8}} & \tfobest{72.0\tfogainup{+1.4}} \\
\cmidrule{1-5}
TAPIP3D~\cite{zhang2026tapip3d}
  & 59.8 & 63.9 & 79.6 & \tfosecond{71.2} \\
\quad + our depth \& poses
  & \tfosecond{74.2\tfogainup{+14.4}} & 69.0\tfogainup{+5.1} & 81.8\tfogainup{+2.2} & 68.4\tfogaindown{$-$2.8} \\
\quad\textbf{+ Ours}
  & \tfobest{75.1\tfogainup{+0.9}} & 69.8\tfogainup{+0.8} & \tfosecond{85.1\tfogainup{+3.3}} & 69.2\tfogainup{+0.8} \\
\bottomrule
\end{tabular*}\vspace{-10pt}
\label{tab:worldtrack_synth}
\end{table}

\section{Additional quantitative results}
\label{sec:supp_quantitative}

\subsection{Additional baseline comparisons}
\label{sec:supp_4d}
Tab.~\ref{tab:supp_4d_tap} and \ref{tab:supp_4d_hot3d} extend our evaluation to additional methods for 3D point tracking (TrackEverything~\cite{jain2026trackeverything}), 3D motion estimation (MoSE3~\cite{cheng2026mose3}), and 4D reconstruction (Any4D~\cite{karhade2025any4d}, Point4D~\cite{jeon2026point4d}).
TrackOpt improves most baselines across both benchmarks, demonstrating its applicability to diverse tracking pipelines.
However, some methods show reduced accuracy on PStudio, where their original depth estimates are more accurate than the fused depth.
We further discuss this limitation in \cref{sec:supp_limitations}.

\subsection{Additional synthetic benchmarks}
\Cref{tab:worldtrack_synth} evaluates TrackOpt on PointOdyssey~\cite{pointodyssey} and Dynamic Replica~\cite{karaev2023dynamicstereo} under the world-coordinate tracking protocol.
Gray rows indicate trackers trained on the evaluation datasets or data from similar domains.
Our refinement consistently improves tracking accuracy over the corresponding teacher-input baselines, including dynamic points on both datasets.
For TAPIP3D on Dynamic Replica, replacing its original depth and camera poses with our teacher estimates reduces dynamic-point accuracy, illustrating a case where the tracker's original geometry can be more accurate than our auxiliary estimates.
Nevertheless, TrackOpt partially recovers this loss, improving APD$_{3D}$ from 68.4 to 69.2.
We further discuss this limitation in \cref{sec:supp_limitations}. Despite such exceptions, the results demonstrate that TrackOpt improves tracking accuracy in nearly all evaluated settings.

\section{Additional ablations and analyses}
\label{sec:supp_ablation}

\begin{figure}[t]
\centering
\includegraphics[width=\linewidth]{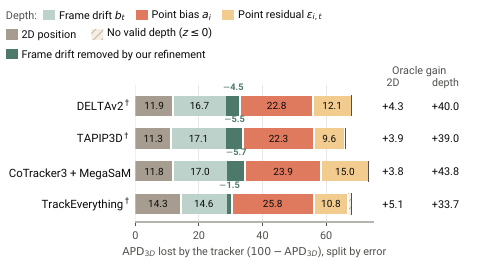}\vspace{-10pt}
\caption{
    \textbf{Error analysis of pretrained 3D tracks.}
    Decomposition of lost APD$_{3D}$ into 2D localization errors and depth errors, including frame-dependent drift, point-specific bias, and residual errors.
    Green indicates the frame-drift error reduced by our refinement.
    Oracle gains report improvements from replacing either 2D positions or depth with ground truth. For the depth error analysis, we decompose log-depth errors into a frame-dependent component shared across tracks, a persistent point-specific bias, and a remaining residual.
We evaluate the contribution of each component to APD$_{3D}$ using oracle corrections.
}
\label{fig:supp_error_budget}\vspace{-10pt}
\end{figure}

\ifdefined\cellcolor\else\errmessage{table needs \string\usepackage{colortbl} in the preamble}\fi
\definecolor{tfobestbg}{rgb}{0.934,0.830,0.842}
\definecolor{tfosecondbg}{rgb}{0.970,0.938,0.943}
\definecolor{tfoup}{rgb}{0.267,0.418,0.368}
\definecolor{tfodown}{rgb}{0.659,0.359,0.279}
\definecolor{tfozero}{rgb}{0.541,0.537,0.518}
\providecommand{\tfobest}[1]{\cellcolor{tfobestbg}{#1}}
\providecommand{\tfosecond}[1]{\cellcolor{tfosecondbg}{#1}}
\providecommand{\tfoshowgain}{1}
\providecommand{\tfogainup}[1]{\ifnum\tfoshowgain=1\,{\tiny\color{tfoup}#1}\fi}
\providecommand{\tfogaindown}[1]{\ifnum\tfoshowgain=1\,{\tiny\color{tfodown}#1}\fi}
\providecommand{\tfogainzero}[1]{\ifnum\tfoshowgain=1\,{\tiny\color{tfozero}#1}\fi}
\providecommand{\tfomissing}{-}

\begin{table}[t]
\centering
\small
\tabcolsep=0.3em
\caption{
    \textbf{Effect of modifying 2D tracks.}
    Comparison of preserving the original 2D correspondences (Ours) with corrections using fitted tubelet reprojections (tublet fitting) or Gaussian temporal smoothing ($\sigma=2$ frames; 2D smoothing).
    All settings use our refined depths.
    We report average APD$_{3D}$ and median 2D localization error on TAP-Vid-3D \texttt{minival}.
    $^\dagger$ denotes teacher depth and pose initialization.
    Small numbers indicate changes from Ours.
}\vspace{-10pt}
\begin{tabular}{l ccc}
\toprule
\textbf{Input} & \textbf{Ours (keep 2D)} & \textbf{tublet fitting} & \textbf{2D smoothing} \\
\midrule
\multicolumn{4}{l}{\emph{APD$_{3D}$ (Avg)~$\uparrow$}} \\
DELTAv2$^\dagger$ & \tfobest{36.88} & 36.61\tfogaindown{$-$0.27} & 35.52\tfogaindown{$-$1.36} \\
TAPIP3D$^\dagger$ & \tfobest{36.42} & 36.21\tfogaindown{$-$0.21} & 35.00\tfogaindown{$-$1.42} \\
CoT3 + DA3 & \tfobest{33.11} & 33.06\tfogaindown{$-$0.05} & 31.87\tfogaindown{$-$1.24} \\
SpaT2 & \tfobest{32.33} & 32.23\tfogaindown{$-$0.10} & 31.20\tfogaindown{$-$1.13} \\
\midrule
\multicolumn{4}{l}{\emph{Median 2D error (px)~$\downarrow$}} \\
DELTAv2$^\dagger$ & \tfobest{1.32} & 1.48\tfogaindown{+0.16} & 1.81\tfogaindown{+0.49} \\
TAPIP3D$^\dagger$ & \tfobest{1.54} & 1.66\tfogaindown{+0.12} & 1.98\tfogaindown{+0.44} \\
CoT3 + DA3 & \tfobest{1.63} & 1.72\tfogaindown{+0.09} & 2.10\tfogaindown{+0.47} \\
SpaT2 & \tfobest{1.89} & 1.98\tfogaindown{+0.09} & 2.32\tfogaindown{+0.43} \\
\bottomrule
\end{tabular}
\vspace{-10pt}

\label{tab:supp_keep2d}
\end{table}

\paragrapht{Oracle error analysis.}
\Cref{fig:supp_error_budget} decomposes 3D tracking errors into contributions from 2D localization and depth estimation, further separating depth errors into frame-dependent drift, point-specific bias, and residual errors.
Across all four trackers, replacing predicted depth with ground truth yields substantially larger APD$_{3D}$ gains (+33.7--43.8) than correcting 2D positions (+3.8--5.1).
The depth error decomposition also reveals substantial frame-dependent and point-specific errors.
Notably, our refinement reduces the error attributed to frame-dependent drift by 1.5--5.7 APD$_{3D}$ points, supporting our use of geometric constraints to correct temporal depth inconsistencies.

\paragrapht{Correcting 2D correspondences.}
We additionally examine whether the available geometric information can improve the original 2D tracks.
Specifically, we replace the tracker's 2D positions with either reprojections of the fitted tubelet models or temporally smoothed trajectories, while retaining our refined depths.
As shown in \cref{tab:supp_keep2d}, tubelet-based correction reduces APD$_{3D}$ by 0.05--0.27 points, while Gaussian smoothing ($\sigma=2$ frames) causes larger drops of 1.13--1.42 points.
Both alternatives also increase 2D localization errors.
Together, these results support preserving the relatively reliable 2D correspondences while focusing refinement on depth inconsistencies.


\ifdefined\cellcolor\else\errmessage{table needs \string\usepackage{colortbl} in the preamble}\fi
\definecolor{tfobestbg}{rgb}{0.934,0.830,0.842}
\definecolor{tfosecondbg}{rgb}{0.970,0.938,0.943}
\definecolor{tfoup}{rgb}{0.267,0.418,0.368}
\definecolor{tfodown}{rgb}{0.659,0.359,0.279}
\definecolor{tfozero}{rgb}{0.541,0.537,0.518}
\providecommand{\tfobest}[1]{\cellcolor{tfobestbg}{#1}}
\providecommand{\tfosecond}[1]{\cellcolor{tfosecondbg}{#1}}
\providecommand{\tfoshowgain}{1}
\providecommand{\tfogainup}[1]{\ifnum\tfoshowgain=1\,{\tiny\color{tfoup}#1}\fi}
\providecommand{\tfogaindown}[1]{\ifnum\tfoshowgain=1\,{\tiny\color{tfodown}#1}\fi}
\providecommand{\tfogainzero}[1]{\ifnum\tfoshowgain=1\,{\tiny\color{tfozero}#1}\fi}
\providecommand{\tfomissing}{-}
\begin{table}[t]
\centering
\footnotesize
\tabcolsep=0.05em
\caption{
    \textbf{Sensitivity to auxiliary input noise.}
    APD$_{3D}$ ($\times 100$) on 148 TAP-Vid-3D \texttt{minival} clips using DELTAv2$^\dagger$ + Ours.
    We perturb one auxiliary input type at a time, keeping the tracker predictions unchanged.
    The $\times 2$ and $\times 3$ settings add noise at one and two times the median error of the original inputs, respectively.
    Depth noise is calibrated across all clips, whereas pose and mask noise are calibrated separately for each subset.
    Translation drift is omitted for PStudio, which has a static camera.
    Small numbers indicate changes relative to clean inputs.
}

\begin{tabular*}{\linewidth}{@{\extracolsep{\fill}}l cccc}
\toprule
\textbf{Perturbation} & DT & ADT & PS & Avg \\
\midrule
Clean inputs (\textbf{Ours}) & 35.1 & 41.3 & 34.1 & 36.8 \\
\midrule
\multicolumn{5}{@{}l}{\emph{Depth maps}} \\
\quad per-frame scale noise $\times$2 & 34.0\tfogaindown{$-$1.1} & 41.2\tfogaindown{$-$0.1} & 33.9\tfogaindown{$-$0.2} & 36.4\tfogaindown{$-$0.4} \\
\quad per-frame scale noise $\times$3 & 32.2\tfogaindown{$-$2.9} & 41.0\tfogaindown{$-$0.3} & 33.6\tfogaindown{$-$0.5} & 35.6\tfogaindown{$-$1.2} \\
\quad scale drift noise $\times$2 & 34.3\tfogaindown{$-$0.8} & 40.3\tfogaindown{$-$1.0} & 32.3\tfogaindown{$-$1.8} & 35.6\tfogaindown{$-$1.2} \\
\quad scale drift noise $\times$3 & 29.3\tfogaindown{$-$5.8} & 39.9\tfogaindown{$-$1.4} & 31.5\tfogaindown{$-$2.6} & 33.6\tfogaindown{$-$3.2} \\
\midrule
\multicolumn{5}{@{}l}{\emph{Camera poses}} \\
\quad rotation noise $\times$2 & 35.0\tfogaindown{$-$0.1} & 41.2\tfogaindown{$-$0.1} & 34.1\tfogainzero{$\pm$0.0} & 36.8\tfogainzero{$\pm$0.0} \\
\quad rotation noise $\times$3 & 34.7\tfogaindown{$-$0.4} & 40.8\tfogaindown{$-$0.5} & 34.0\tfogaindown{$-$0.1} & 36.5\tfogaindown{$-$0.3} \\
\quad translation noise $\times$2 & 34.9\tfogaindown{$-$0.2} & 41.3\tfogainzero{$\pm$0.0} & -- & -- \\
\quad translation noise $\times$3 & 34.8\tfogaindown{$-$0.3} & 41.4\tfogainup{+0.1} & -- & -- \\
\midrule
\multicolumn{5}{@{}l}{\emph{Instance masks}} \\
\quad instance drop noise $\times$2 & 35.1\tfogainzero{$\pm$0.0} & 41.4\tfogainup{+0.1} & 34.0\tfogaindown{$-$0.1} & 36.8\tfogainzero{$\pm$0.0} \\
\quad instance drop noise $\times$3 & 35.1\tfogainzero{$\pm$0.0} & 41.3\tfogainzero{$\pm$0.0} & 34.0\tfogaindown{$-$0.1} & 36.8\tfogainzero{$\pm$0.0} \\
\bottomrule
\end{tabular*}
\label{tab:supp_noise}
\end{table}

\ifdefined\cellcolor\else\errmessage{table needs \string\usepackage{colortbl} in the preamble}\fi
\definecolor{tfobestbg}{rgb}{0.934,0.830,0.842}
\definecolor{tfosecondbg}{rgb}{0.970,0.938,0.943}
\definecolor{tfoup}{rgb}{0.267,0.418,0.368}
\definecolor{tfodown}{rgb}{0.659,0.359,0.279}
\definecolor{tfozero}{rgb}{0.541,0.537,0.518}
\providecommand{\tfobest}[1]{\cellcolor{tfobestbg}{#1}}
\providecommand{\tfosecond}[1]{\cellcolor{tfosecondbg}{#1}}
\providecommand{\tfoshowgain}{1}
\providecommand{\tfogainup}[1]{\ifnum\tfoshowgain=1\,{\tiny\color{tfoup}#1}\fi}
\providecommand{\tfogaindown}[1]{\ifnum\tfoshowgain=1\,{\tiny\color{tfodown}#1}\fi}
\providecommand{\tfogainzero}[1]{\ifnum\tfoshowgain=1\,{\tiny\color{tfozero}#1}\fi}
\providecommand{\tfomissing}{-}

\begin{table}[hbt]
\centering
\footnotesize
\tabcolsep=0.05em
\caption{
    \textbf{Runtime comparison.}
    Per-clip latency (seconds) for 16, 50, and 150 frames, measured on an NVIDIA RTX 5880 Ada GPU and an AMD EPYC 7543 CPU.
    Baseline runtimes include their depth and camera estimation, while ours separates auxiliary model inference from geometric refinement.
    Sparse uses benchmark queries with support tracks, whereas dense uses 4{,}000 output tracks (DELTAv2: all pixels).
    GPU inference excludes model loading and frame decoding; refinement uses one CPU core, with GPU-assisted RANSAC for 150-frame clips.
    Refinement times are averaged over 16 TAP-Vid-3D \texttt{minival} clips.
}
\begin{tabular*}{\linewidth}{@{\extracolsep{\fill}}l cc cc cc}
\toprule
\multirow{2}[2]{*}{\textbf{Component}} & \multicolumn{2}{c}{16 frames} & \multicolumn{2}{c}{50 frames} & \multicolumn{2}{c}{150 frames} \\
\cmidrule(lr){2-3}\cmidrule(lr){4-5}\cmidrule(lr){6-7}
 & Sparse & Dense & Sparse & Dense & Sparse & Dense \\
\midrule
\multicolumn{7}{l}{\textit{Baselines with their depth / camera model (one GPU)}} \\
\hspace{0.6em}DELTAv2~\cite{ngo2025deltav2} + UniDepth~\cite{piccinelli2025unidepthv2}
  & 2.2 & 16.0 & 6.9 & 50.1 & 20.6 & 150.4 \\
\hspace{0.6em}TAPIP3D~\cite{zhang2026tapip3d} + MegaSaM~\cite{li2025megasam}
  & 31.0 & 35.9 & 96.8 & 112.2 & 290.5 & 336.7 \\
\midrule
\multicolumn{7}{l}{\textit{Ours: input models (one GPU)}} \\
\hspace{0.6em}UniDepthV2~\cite{piccinelli2025unidepthv2}
  & \multicolumn{2}{c}{0.5} & \multicolumn{2}{c}{1.5} & \multicolumn{2}{c}{4.6} \\
\hspace{0.6em}MoGe-3~\cite{kong2026moge3}
  & \multicolumn{2}{c}{4.7} & \multicolumn{2}{c}{14.6} & \multicolumn{2}{c}{43.7} \\
\hspace{0.6em}DA3~\cite{depthanything3}
  & \multicolumn{2}{c}{6.8} & \multicolumn{2}{c}{21.2} & \multicolumn{2}{c}{63.7} \\
\hspace{0.6em}SAM~3~\cite{carion2025sam3segmentconcepts}, one prompt
  & \multicolumn{2}{c}{2.7} & \multicolumn{2}{c}{8.6} & \multicolumn{2}{c}{25.7} \\
\cmidrule(lr){2-7}
\hspace{0.6em}Sum
  & \multicolumn{2}{c}{14.7} & \multicolumn{2}{c}{45.9} & \multicolumn{2}{c}{137.7} \\
\addlinespace[2pt]
\multicolumn{7}{l}{\textit{Ours: refinement (one CPU core, plus GPU at 150 frames)}} \\
\hspace{0.6em}Depth fusion
  & 0.0 & 0.1 & 0.2 & 0.2 & 0.7 & 0.9 \\
\hspace{0.6em}Grouping
  & 1.5 & 1.7 & 2.7 & 3.1 & 8.6 & 9.8 \\
\hspace{0.6em}Tubelet RANSAC
  & 3.8 & 4.0 & 8.0 & 8.2 & 47.2 & 45.9 \\
\hspace{0.6em}Static decision
  & 1.1 & 1.1 & 2.0 & 2.2 & 9.7 & 12.0 \\
\hspace{0.6em}World anchoring
  & 0.5 & 0.6 & 1.6 & 1.9 & 10.6 & 12.8 \\
\hspace{0.6em}Other
  & 0.1 & 0.2 & 0.3 & 0.6 & 1.1 & 5.6 \\
\cmidrule(lr){2-7}
\hspace{0.6em}Sum
  & 7.1 & 7.7 & 14.8 & 16.1 & 77.9 & 87.0 \\
\midrule
\textbf{Ours, added (s)}
  & \textbf{21.8} & \textbf{22.4} & \textbf{60.7} & \textbf{62.1} & \textbf{215.6} & \textbf{224.8} \\
\bottomrule
\end{tabular*}
\label{tab:latency_ours}
\end{table}

\paragrapht{Sensitivity to auxiliary input noise.}
We evaluate the robustness of TrackOpt by independently perturbing auxiliary depth maps, camera poses, and instance masks on TAP-Vid-3D \texttt{minival} (\cref{tab:supp_noise}).
We calibrate the perturbations to the median errors of the original inputs, measured against ground truth, and add noise at one ($\times 2$) or two ($\times 3$) times these levels while preserving the original input errors.
Specifically, we introduce frame-wise scale noise or temporal drift in depth, rotational random walks or camera-path scale drift in poses, and random instance dropping in masks.
The tracker's predictions remain unchanged.
Even at $\times 3$ noise, TrackOpt retains improvements over the unrefined tracker, with average APD$_{3D}$ decreasing by at most 3.2 points relative to clean inputs.
Pose rotation and instance-mask perturbations have particularly limited impact (at most 0.3 points), while depth-scale drift is more challenging.
These results demonstrate that TrackOpt remains effective under imperfect auxiliary inputs, although substantial depth errors can limit its gains.

\section{Runtime analysis}
\label{sec:supp_runtime}

\Cref{tab:latency_ours} reports the runtime of TrackOpt, separating auxiliary model inference from geometric refinement.
Since existing 3D tracking pipelines often rely on external depth and camera estimation, we also report baseline runtimes including these components for context.
Our refinement requires only 7--16 seconds for clips of up to 50 frames on a single CPU core, compared with 15--46 seconds for auxiliary model inference.
For 150-frame clips, refinement takes 78--87 seconds, compared with 138 seconds for auxiliary inference.
These results indicate that TrackOpt introduces a reasonable computational overhead relative to the geometric estimation pipelines commonly used in 3D tracking, while providing substantial improvements without retraining.


\section{Additional qualitative results}
\label{sec:supp_qualitative}

\begin{figure}[t]
\centering
\includegraphics[width=\linewidth]{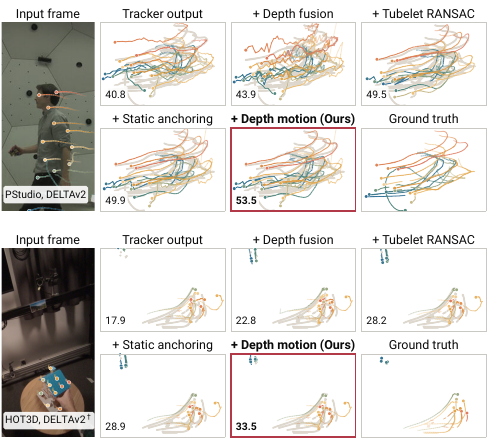}  
\caption{
    \textbf{Qualitative ablation.}
    Progressive refinement of 3D trajectories on PStudio (top) and HOT3D (bottom).
    Each example shows the input frame with selected tracks and top-view visualizations after each ablation step, alongside ground-truth trajectories (gray).
    The numbers indicate clip-level APD$_{3D}$ ($\times 100$).
    Successive refinement stages improve trajectory consistency and alignment with ground truth, increasing APD$_{3D}$ from 40.8 to 53.5 on PStudio and from 17.9 to 33.5 on HOT3D.
}
\label{fig:supp_qual_abl}
\end{figure}

\paragraph{Ablation.}
\Cref{fig:supp_qual_abl} visualizes the progressive improvements from each component of TrackOpt on PStudio and HOT3D.
Depth fusion improves the initial trajectories, while subsequent tubelet fitting, static world anchoring, and depth motion refinement further correct their geometric inconsistencies.
The resulting trajectories closely follow the ground truth, with APD$_{3D}$ improving from 40.8 to 53.5 on PStudio and from 17.9 to 33.5 on HOT3D.
These examples highlight the complementary contributions of our refinement stages beyond depth fusion alone.

\begin{figure*}[t]
\centering
\includegraphics[width=\linewidth]{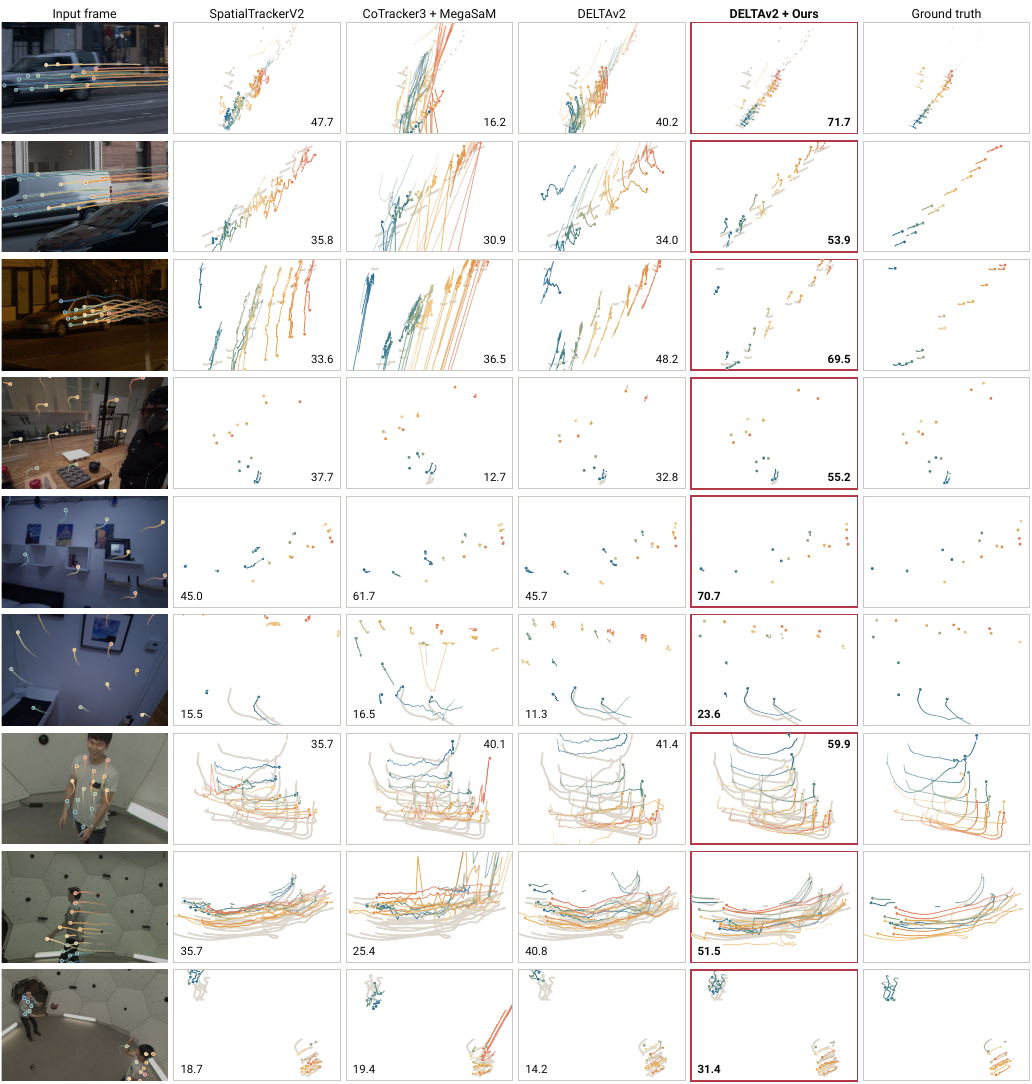}
\caption{\textbf{Qualitative results on TAP-Vid-3D.}}
\label{fig:supp_qual_tap}
\end{figure*}

\begin{figure*}[t]
\centering
\includegraphics[width=\linewidth]{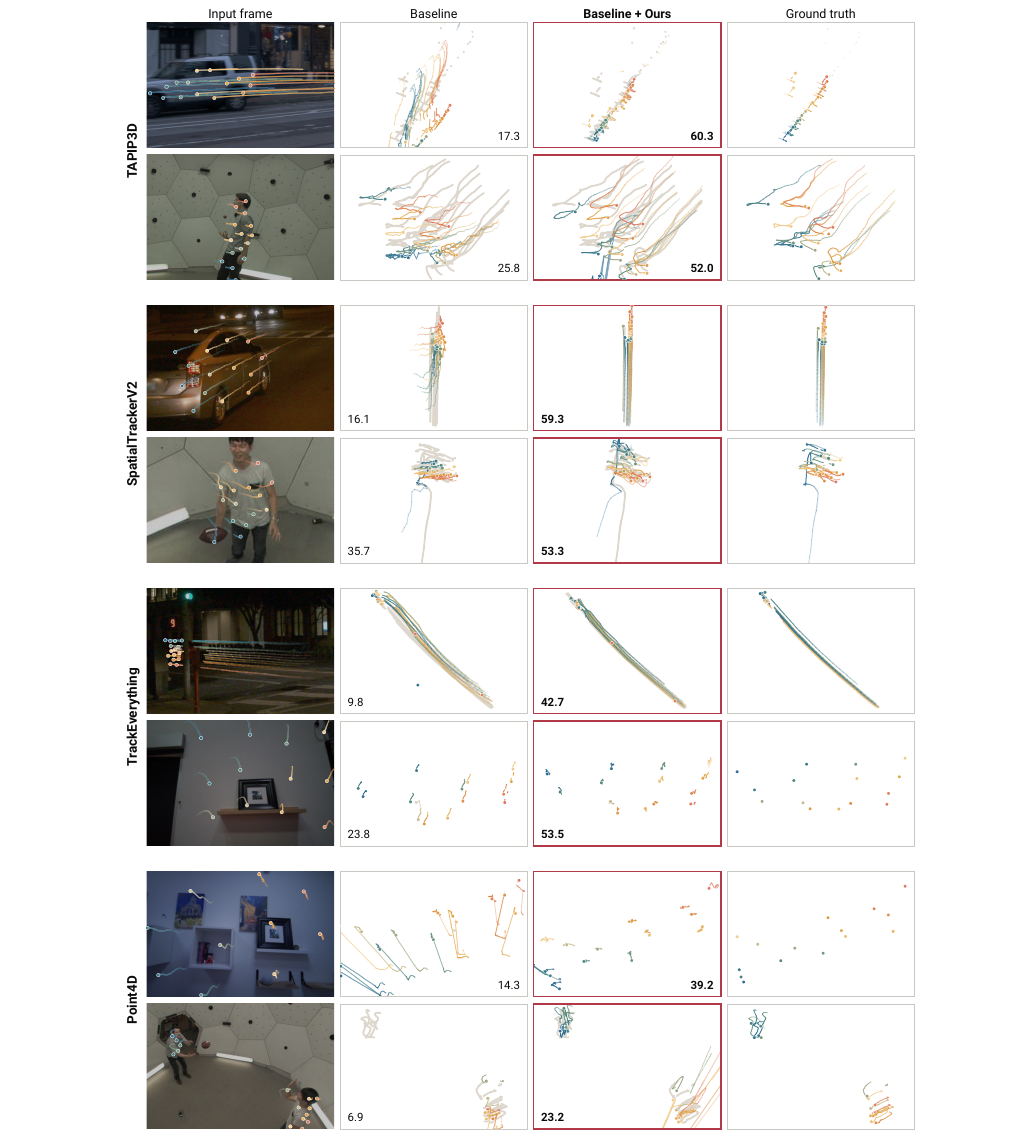}
\caption{
    \textbf{Qualitative comparisons across various baselines on TAP-Vid-3D.}
    We compare 3D trajectories predicted by different pretrained trackers before and after applying TrackOpt, alongside ground truth.
    Our refinement corrects depth inconsistencies and improves trajectory alignment with ground truth across diverse tracking pipelines.
}
\label{fig:supp_qual_base}
\end{figure*}

\begin{figure*}[t]
\centering
\centering\includegraphics[width=\linewidth]{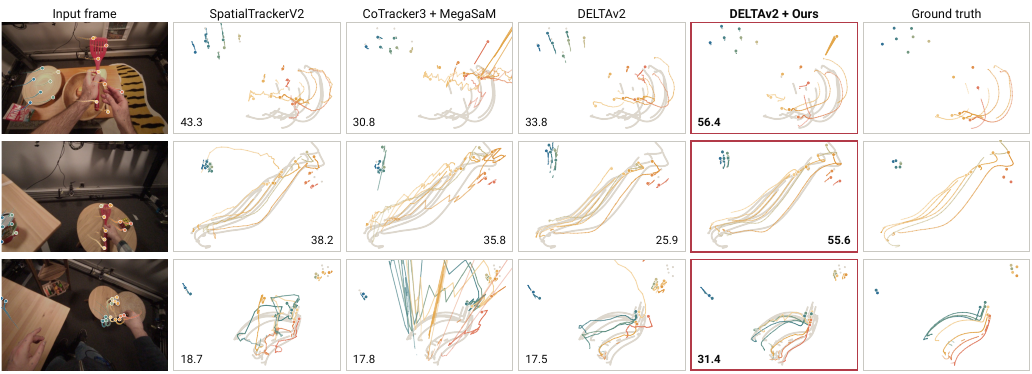}
\caption{\textbf{Qualitative results on HOT3D.}}
\label{fig:supp_qual_ho}
\end{figure*}

\paragraph{TAP-Vid-3D and HOT3D.}
Fig.~\ref{fig:supp_qual_tap},  \ref{fig:supp_qual_base} and \ref{fig:supp_qual_ho} present additional qualitative comparisons of DELTAv2 with our refinement against SpatialTrackerV2, CoTracker3 + MegaSaM, and the original DELTAv2, using the same top-view visualization as in the main paper.
For moving cameras, ground-truth poses transform all trajectories into the first-frame camera coordinate system.
We encourage readers to explore the supplementary interactive HTML viewer and videos, which provide freely navigable 3D visualizations and temporal comparisons of the tracking results, respectively, allowing the improvements from our refinement to be examined in greater detail.

\section{Limitations and failure cases}
\label{sec:supp_limitations}
\begin{figure*}[t]
\centering
\includegraphics[width=\linewidth]{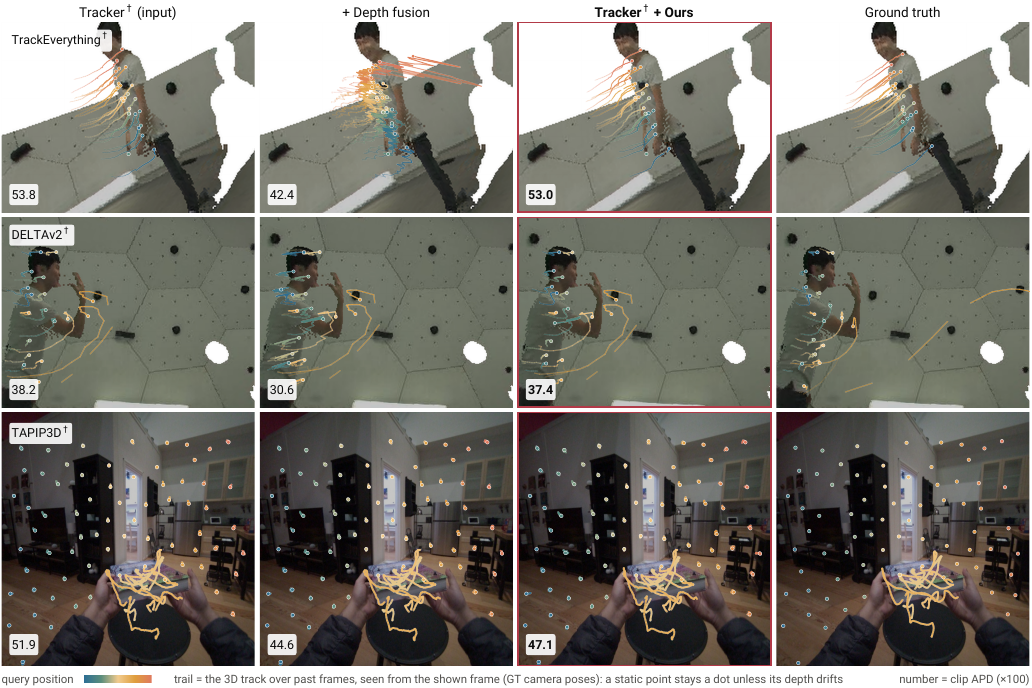}
\caption{
    \textbf{Failure cases and recovery from inaccurate depth fusion.}
    Examples where the tracker's original depth estimates are more accurate than the fused auxiliary depths, leading to an initial drop in APD$_{3D}$.
    Subsequent geometric refinement recovers 93.0\%, 89.5\%, and 34.2\% of these losses (top to bottom), respectively.
    Although the final predictions do not always surpass the original tracker, these cases illustrate how geometric refinement can mitigate errors introduced by depth fusion.
}

\label{fig:supp_failure}
\end{figure*}

TrackOpt may be affected by sparse trajectories, non-rigid motion, inaccurate object grouping, and errors in initial geometry.
To mitigate these issues, we incorporate support tracks, robust grouping, and multi-source depth fusion, whose effectiveness is evaluated in the main paper and supplementary experiments.
Nevertheless, depth fusion can degrade tracking accuracy when the tracker's original depth is more accurate than the auxiliary estimates, as illustrated in \cref{fig:supp_failure}.
Subsequent geometric refinement recovers much of the lost accuracy in some cases, although the final predictions do not always surpass the original tracker.
These cases highlight the remaining dependence on auxiliary depth quality while demonstrating the ability of geometric refinement to mitigate errors introduced during depth fusion.


\end{document}